\documentclass[10pt,twocolumn,letterpaper]{article}
\usepackage[pagenumbers]{cvpr}%

\usepackage[T1]{fontenc}
\usepackage{tabularx}
\usepackage{colortbl}%
\usepackage{algorithm}
\usepackage{algpseudocode}

\usepackage{microtype}

\makeatletter\renewcommand\paragraph{\@startsection{paragraph}{4}{\z@}{.5em \@plus .2em \@minus .1em}{-1em}{\normalfont\normalsize\bfseries}}\makeatother

\definecolor{cvprblue}{rgb}{0.21,0.49,0.74}
\usepackage[pagebackref,breaklinks,colorlinks,allcolors=cvprblue]{hyperref}
\hypersetup{
  pdftitle    = {RETAIN: Online Visual Query Localisation with Bounded Object-Level Memory},
  pdfauthor   = {Sparsh Rastogi, Toan Nguyen, Chinmaya Panigrahy, Jatin Bedi, Flora D. Salim},
  pdfsubject  = {Online bounded object-level visual memory for egocentric video and embodied agents},
  pdfkeywords = {RETAIN, visual query localisation, visual query localization, VQL, egocentric video, streaming video, streaming video memory, long-term visual memory, online video understanding, bounded memory, object-level memory, memory for vision-language models, memory for vision-language-action models, VLM, VLA, embodied agents, Ego4D, VQ2D}
}

\graphicspath{{figures/}}

\title{RETAIN: Online Visual Query Localisation with Bounded Object-Level Memory}
\author{Sparsh Rastogi\textsuperscript{1}\quad
Toan Nguyen\textsuperscript{1}\quad
Chinmaya Panigrahy\textsuperscript{2}\quad
Jatin Bedi\textsuperscript{2}\quad
Flora D. Salim\textsuperscript{1*}\\[0.4em]
\textsuperscript{1}University of New South Wales, Sydney, Australia\\
\textsuperscript{2}Thapar Institute of Engineering and Technology, Patiala, India
}
\newcommand{\suppname}{the appendix}
\newcommand{\mainpaper}{}
\newcommand{\suppstart}{\appendix}
\newcommand{\abstractlinks}{ Our code is available at \url{https://github.com/SparshRastogi/RETAIN} alongside an interactive demo at \url{https://sparshrastogi.github.io/RETAIN}.}
\newif\ifpreprint \preprinttrue%
\newcommand{\runtimefloat}{!h}%
\providecommand{\pending}{\textcolor{red}{--}}%
\providecommand{\cmk}{\checkmark}
\providecommand{\xmk}{$\times$}
\providecommand{\abmetrics}{tAP$_{25}$ & tAP & stAP$_{25}$ & stAP & Succ. & Rec.}
\providecommand{\dflt}{\textit{(default)}}
\providecolor{oursrow}{HTML}{FBE7DA}%
\providecolor{keyrow}{HTML}{E6EEF7}%
\begin{document}
\maketitle
{\renewcommand{\thefootnote}{*}\footnotetext{For correspondence, please reach out to Flora D. Salim at \texttt{flora.salim@unsw.edu.au}.}}
\begin{abstract}
With the growing adoption of smart glasses, wearable cameras and \ifpreprint embodied agents such as autonomous robots\fi, an increasing amount of egocentric video is becoming available, powering applications such as lost-object retrieval, personalised assistance and robot navigation. Many of these applications rely on visual query localisation (VQL), which involves localising the most recent occurrence of a given object in previously observed video. However, existing VQL methods mostly operate offline, storing the entire recording and searching it for every query, which causes storage and latency to grow with the video length and makes their deployment on edge devices impractical. To address this, we propose RETAIN, an online, memory-based VQL framework that condenses the \ifpreprint video stream into a bounded object-level memory containing a fixed number of slots\fi. As the video streams, each object either updates its existing slot or occupies a new one, thereby maintaining the track of its latest occurrence. At inference time, queries are answered solely from these slots using lightweight learned components, without revisiting the video. On the Ego4D VQ2D benchmark, RETAIN achieves relative gains of 30\% in temporal AP$_{25}$ and 5\% in spatio-temporal AP$_{25}$ over the best offline method, while keeping its storage fixed regardless of video length and answering queries 10--44$\times$ faster on average.\abstractlinks{}
\end{abstract}

\section{Introduction}
\label{sec:background}

\makeatletter\global\@topnum\z@\makeatother
\begin{figure}[t]
  \centering
  \includegraphics[width=\linewidth]{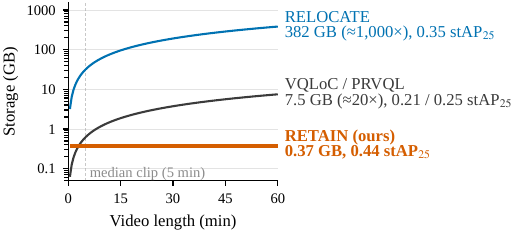}
  \caption{Storage requirements of RETAIN and offline VQL methods as a function of video length.}
  \label{fig:teaser}
\end{figure}

\begin{table}[t]\centering\small
\setlength{\tabcolsep}{4pt}
\caption{Comparison of RETAIN with existing VQL methods in terms of operational settings and complexity for an arbitrary video containing $T$ frames.}
\label{tab:setting}
\begin{tabular}{@{}lccccc@{}}\toprule
Method & Bounded & Online & \begin{tabular}[b]{@{}c@{}}Query-\\agnostic\end{tabular} & \begin{tabular}[b]{@{}c@{}}Space\\compl.\end{tabular} & \begin{tabular}[b]{@{}c@{}}Time\\compl.\end{tabular}\\\midrule
VQLoC & \xmk & \xmk & \xmk & $\mathcal{O}(T)$ & $\mathcal{O}(T)$\\
PRVQL & \xmk & \xmk & \xmk & $\mathcal{O}(T)$ & $\mathcal{O}(T)$\\
HERO-VQL & \xmk & \xmk & \xmk & $\mathcal{O}(T)$ & $\mathcal{O}(T)$\\
EAGLE & \xmk & \xmk & \xmk & $\mathcal{O}(T)$ & $\mathcal{O}(T)$\\
RELOCATE & \xmk & \xmk & \cmk & $\mathcal{O}(T)$ & $\mathcal{O}(T)$\\
ESOM & \xmk & \cmk & \cmk & $\mathcal{O}(T)$ & $\mathcal{O}(T)$\\\midrule
RETAIN (ours) & \cmk & \cmk & \cmk & $\mathbf{\mathcal{O}(1)}$ & $\mathbf{\mathcal{O}(1)}$\\
\bottomrule\end{tabular}
\end{table}

\begin{figure*}[t]
  \centering
  \includegraphics[width=\textwidth]{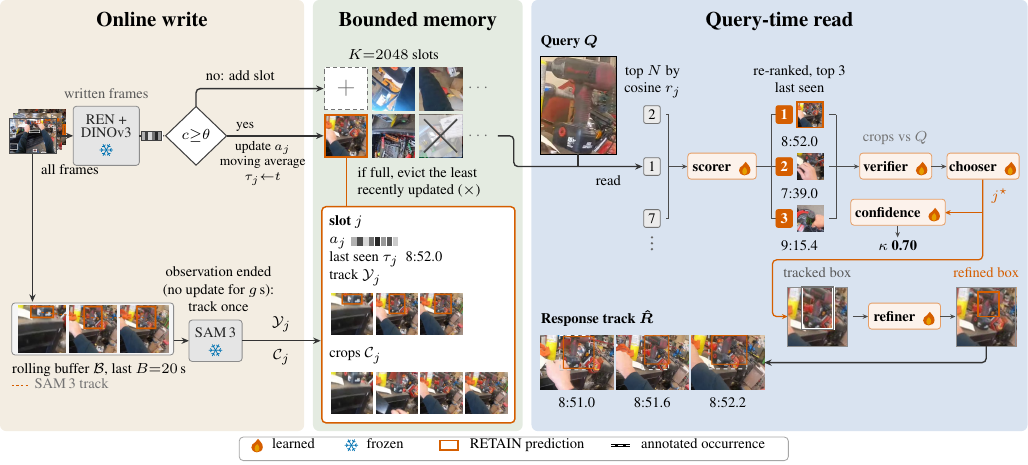}
  \caption{Architectural overview of the RETAIN framework, showcasing its three key components: the online write (left), the bounded memory (middle) and the query-time read (right).}
  \label{fig:method}
\end{figure*}

With the growing adoption of devices such as smart glasses, wearable cameras and autonomous robots, egocentric video is becoming an increasingly prevalent data modality~\cite{grauman2022ego4d,egoexo4d,aria}. Such video captures activity from a first-person perspective, reflecting the observer's interactions with the environment. As the observer carries out everyday tasks, it records where objects are placed, moved and used, providing a detailed visual record of the surroundings. These recordings enable a wide variety of applications~\cite{plizzari2024outlook}, such as lost-object retrieval~\cite{barmann2022keys}, personalised wearable intelligence~\cite{aria}, and task planning and navigation for autonomous robots~\cite{remembr}. However, these devices operate at the edge with limited memory and compute while recording continuously, so enabling such applications requires solutions that are efficient in both storage and latency.

These applications share a common requirement, namely localising a specific object instance within previously observed video, such as a set of misplaced keys or a tool required for a task. Visual query localisation (VQL)~\cite{grauman2022ego4d} formalises this requirement, where, given an image crop of an object, referred to as the visual query, the goal is to localise the object in space and time at its most recent occurrence in the video. Existing approaches to VQL either detect and track the object frame by frame~\cite{grauman2022ego4d,nfm,cocoformer}, relate the query to the video in a single stage~\cite{vqloc,prvql,herovql,eagle}, or retrieve the object from precomputed per-frame features~\cite{relocate,ren}. However, all these approaches assume an offline setting, in which the entire recording remains available and can be revisited once the query is known. This requires storing everything the device has observed and revisiting it whenever a query is issued, rendering these approaches unsuitable for practical deployment on edge devices.

A memory-based online setting addresses this limitation by processing the video in a single pass as it streams, before any query is known, and answering each query from a memory constructed during observation. Although this is an active area of research~\cite{esom}, the solutions proposed so far fall considerably short of the accuracy of offline methods, which limits their practical deployment. An effective online solution must therefore reconcile efficiency with accuracy, maintaining a memory whose size is independent of the length of the video and answering queries with low latency, while remaining competitive with offline methods.

To address these requirements, we propose RETAIN, an online VQL framework that condenses the video stream into a compact, object-level memory of fixed size. Rather than storing video frames, RETAIN maintains a fixed number of object slots in memory, each holding only the most recent observation of a single object, which is precisely what a query requires. As the video streams, every observed object either refreshes its slot or claims a new one, and each observation is tracked over a short buffer of recent frames before these are discarded. At query time, the most relevant slot is retrieved and refined by lightweight learned components to answer the query from the memory alone, without ever revisiting the video.

We evaluate RETAIN on the validation split of the Ego4D VQ2D benchmark~\cite{grauman2022ego4d}, where it outperforms all offline methods on most metrics, improving tAP$_{25}$ by 30\% (relative), while remaining competitive on the others (Table~\ref{tab:main}). Furthermore, its memory remains bounded irrespective of the video length (Table~\ref{tab:setting}), requiring 20--1000$\times$ less storage than offline methods for one hour of video, while being 10--44$\times$ faster on average (Fig.~\ref{fig:teaser}, Table~\ref{tab:efficiency}). The key contributions of this work can be summarised as follows:
\begin{itemize}
  \item We propose RETAIN, to the best of our knowledge the first online VQL framework with a fixed-size memory. Despite never revisiting the video, RETAIN outperforms offline methods on the Ego4D VQ2D benchmark with substantially lower storage and latency.
  \item We design an object-level memory that retains only the most recent observation of each object, which preserves precisely the information a query requires while remaining bounded irrespective of the video length.
  \item We introduce lightweight write and read operators for this memory, which track each observation as it ends and resolve ambiguous candidates at query time, and analyse the role of each component through extensive ablations.
\end{itemize}

\section{Related Work}
\label{sec:related-work}

\paragraph{Object localisation in video.}
Localising a specific object in video was first studied as instance retrieval, using hand-crafted local descriptors~\cite{lowe2004sift,sivic2003videogoogle} and later learned convolutional features~\cite{razavian2014cnn} combined with object detectors~\cite{fasterrcnn} and trackers~\cite{stark}. These approaches, however, generalised poorly to unseen objects~\cite{owod} and domains~\cite{dafasterrcnn}. Self-supervised foundation models~\cite{dino,dinov2,dinov3} and the promptable segmentation models built upon them~\cite{sam,sam2,sam3} have since largely addressed this limitation. On their own, however, they remain insufficient for VQL. Their features capture visual similarity rather than instance identity, which makes it difficult to separate the queried object from similar-looking distractors~\cite{ilias,relocate}. Moreover, their dense patch features lack an object-level organisation~\cite{regionrevisited,ren}, so small or briefly visible objects are easily overlooked in long recordings~\cite{ilias}, motivating the development of specialised methods for VQL.

\paragraph{Visual query localisation.}
Specialised methods for VQL follow two lines of work. The first relates the query to the video directly, which helps to distinguish the queried instance from similar-looking objects. These methods either detect the query in every frame and track it around the most recent detection~\cite{grauman2022ego4d,nfm,cocoformer}, or establish query-to-video correspondences in a single stage~\cite{vqloc,prvql,herovql,eagle}. Since this processing depends on the query, it must be repeated for every query. The second line avoids this by encoding each frame once into query-independent region tokens, from which the object is retrieved~\cite{relocate,ren}, at the cost of additional refinement to separate the queried instance from similar candidates. However, both lines operate offline, storing the entire recording and searching it for every query, so that storage and latency grow with the length of the video, thus making them infeasible for practical deployment and motivating research into online methods.

\paragraph{Memory-based methods.}
ESOM~\cite{esom} proposes the online setting for VQL. However, its memory remains unbounded, and its performance falls far below that of offline methods. Bounded memories for streaming video have also been explored beyond VQL, yet they either serve a single object specified in advance~\cite{xmem,cutie,sam2} or compress past frames by time~\cite{moviechat,flashvstream}, and therefore do not retain the location of arbitrary objects. In contrast, RETAIN condenses the stream into a memory of fixed size, in which region tokens are associated by appearance into object slots and only the latest observation of each object is tracked and retained. It thereby bounds both storage and query time independently of the video length, while matching or surpassing offline methods in accuracy.

\section{Method}
\label{sec:method}

RETAIN localises visual queries from a bounded memory that is constructed online, through a write and a read stage, as shown in Fig.~\ref{fig:method}. During observation, the write stage condenses the incoming video stream into a fixed number of object slots. Each frame is encoded into object-level region tokens that update their corresponding slots, and the most recent observation of each object is tracked once and stored in its slot. At query time, the read stage retrieves candidate slots for the visual query, re-ranks them with a learned scorer, and selects, refines and scores one candidate to produce the response track, without revisiting the video. Both stages are described in detail in Secs.~\ref{sec:write} and~\ref{sec:read}, after the problem formulation below.

\paragraph{Problem formulation.}
Let $V=(f_t)_{t=1}^{T}$ denote a video observed as a stream of frames, and let $Q$ denote a visual query, specified as a bounding box around an object in a reference image and issued at time $t_q\le T$. The objective is to predict a response track $R=\{b_t\}_{t=t_s}^{t_e}$ with $t_e<t_q$, which localises the most recent occurrence of the queried object before $t_q$ by a bounding box $b_t$ in each of its frames. In the online setting, each frame is accessible only at the time it is observed and cannot be revisited. The information required to answer queries is therefore maintained in a memory $M_t$ whose size is independent of $t$. This memory is updated at every time step by a write operator $M_t=\mathcal{W}(M_{t-1},f_t)$, which additionally has access to a small rolling buffer of the frames from the last $B$ seconds, and is accessed at query time by a read operator $\hat R=\mathcal{R}(M_{t_q},Q)$, which predicts the required response track from the memory alone.

\subsection{Online Memory Construction}
\label{sec:write}

The write operator $\mathcal{W}$ writes and updates the slots of the memory. It operates in two stages, object-level encoding and online tracking (Fig.~\ref{fig:method}, left), which are described in the following paragraphs. Since the query object is not known in advance, both stages are applied to every object encountered in the video.

\paragraph{Object-level encoding.}
The memory stores object-level representations, which are used both to associate observations of the same object over time and to compare stored objects with the visual query. Dense patch features are ill-suited to this purpose, since a single frame yields thousands of patch tokens, none of which corresponds to a distinct object~\cite{regionrevisited,relocate}. We therefore encode each frame sampled for writing with region tokens~\cite{ren}. A grid of point prompts is grouped into regions, each with a bounding box $b_i$ and a representative point $p_i$, and each token $x_i$ is obtained by pooling the features of a frozen visual backbone $E$ over its region. Each written frame $f_t$ is thus represented by a set of region tokens $X_t=\{(x_i,b_i,p_i)\}_{i=1}^{N_t}$, examples of which are shown in \suppname{}.

\paragraph{Object-slot memory.}
The memory consists of at most $K$ slots, each of which represents one object instance and retains its most recent appearance. Since an object may leave the view and reappear later, we divide the updates of a slot into \emph{observations}. An observation is a period in which the slot is updated at intervals of at most $g$ seconds, and a longer gap ends it. Slot $j$ stores a unit-norm appearance vector $a_j$, the time $\tau_j$ of its most recent update, the start time $s_j$ of its current observation and the writes $\mathcal{H}_j$ of that observation. Once the observation has ended, the slot additionally holds its track and a small set of image crops of the object, which are obtained by the tracking stage described below. When frame $f_t$ is written, each of its tokens is normalised, $\hat x_i=x_i/\|x_i\|$, and associated with its most similar slot,
\begin{equation}
j_i=\arg\max_j a_j^{\top}\hat x_i,\qquad c_i=a_{j_i}^{\top}\hat x_i.
\label{eq:match}
\end{equation}
If $c_i\ge\theta$, the token is regarded as a re-observation of that object, and the slot is updated as
\begin{equation}
a_j\leftarrow\frac{(1-\mu)\,a_j+\mu\,\bar x_j}{\|(1-\mu)\,a_j+\mu\,\bar x_j\|},\qquad \tau_j\leftarrow t,
\label{eq:update}
\end{equation}
where $\bar x_j$ denotes the mean of the normalised tokens assigned to slot $j$ and $\mu$ controls the update rate. If the previous update lies more than $g$ seconds in the past, a new observation starts and $s_j\leftarrow t$. If instead $c_i<\theta$, the token initialises a new slot with $a=\hat x_i$ and $s=\tau=t$, and once all $K$ slots are occupied, the least recently updated slot, $\arg\min_j\tau_j$, is evicted. Since $\tau_j$ is overwritten at every update, each slot records when its object was last observed, which is precisely the quantity required to answer a query, while earlier observations of the same object are absorbed rather than stored separately.

\paragraph{Online tracking of observations.}
The slot memory localises an object only in the sparsely sampled frames that are written, whereas a response track requires a bounding box in every frame of the occurrence. To obtain such dense localisation, each observation is tracked once it has ended. Since past frames are not stored, the write operator keeps a rolling buffer $\mathcal{B}$ of the frames from the last $B$ seconds. When a slot has not been updated for $g$ seconds, its observation is considered complete, and a frozen promptable video tracker $\mathcal{T}$~\cite{sam3} is applied to the buffer, prompted with a point on the object from the slot's best-matching write. The tracker follows the object backward through the buffered frames and forward on incoming frames until the object is lost, so that each track lies within the buffer. The resulting track $\mathcal{Y}_j$ is stored in the slot and replaces the track of any earlier observation. While its frames are still in the buffer, the slot also keeps a small set $\mathcal{C}_j$ of image crops of the object, cut out around the tracked boxes in a few frames spread along the track. As frames leave the buffer once they are older than $B$ seconds, these crops are the only visual record of the object's latest appearance, and they allow the read operator to verify a candidate and to refine its boxes (Sec.~\ref{sec:localise}). An observation that is still in progress when a query is issued is tracked at that moment.

\subsection{Retrieval and Localisation}
\label{sec:read}

The read operator $\mathcal{R}$ is responsible for identifying the slot in memory that corresponds to the most recent occurrence of the queried object. Candidate slots are first retrieved by their appearance similarity to the query. As look-alike objects and earlier observations of the queried object may score as high as the correct slot, the candidates are re-ranked by a learned scorer that also exploits temporal information, and the top candidates are verified against their stored crops. The track of the selected candidate is then refined and assigned a confidence score to form the final response (Fig.~\ref{fig:method}, right).

\paragraph{Candidate retrieval.}
The visual query is encoded with the same frozen backbone $E$ by pooling its features over the query box, which yields a unit-norm descriptor $\bar q$ in the same space as the slot appearance vectors. Each slot updated before the query, $\tau_j<t_q$, is scored by its cosine similarity to the query,
\begin{equation}
r_j=a_j^{\top}\bar q.
\label{eq:read}
\end{equation}
Since slots updated at nearly the same time often describe the same object, a temporal non-maximum suppression, similar to~\cite{relocate}, discards slots whose last update lies close in time to that of a higher-scoring slot, and the $N$ highest-scoring remaining slots form the candidate set $\mathcal{J}_N$. Each candidate $j$ proposes the interval $w_j=[s_j,\ \tau_j+\delta]$, that is, its most recent observation extended by a small margin $\delta$, as an estimate of the occurrence.

\paragraph{Learned re-ranking.}
The similarity $r_j$ only captures appearance while disregarding the temporal evidence stored in memory. We therefore use a learned scorer to re-rank the candidates in $\mathcal{J}_N$. Operating solely on the stored slot state, the scorer describes each candidate by a feature vector $\phi_j$ that comprises its similarity and rank, the recency and frequency of its updates, its spatial position, its relation to the other candidates and properties of the query, such as its size and the elapsed time. A shared multilayer perceptron $h$ embeds each candidate, and its score combines this embedding with the mean embedding of the candidate set, which provides context~\cite{deepsets},
\begin{equation}
u_j=v^{\top}\Big[\,h(\phi_j)\,;\ \tfrac1N\textstyle\sum_{k\in\mathcal{J}_N}h(\phi_k)\Big].
\label{eq:rerank}
\end{equation}
The scorer is trained to minimise the expected temporal cost of its selection,
\begin{equation}
\mathcal{L}=\frac{1}{|\mathcal{Q}|}\sum_{q\in\mathcal{Q}}\ \sum_{j\in\mathcal{J}_N}\pi_j\,\big(1-\mathrm{tIoU}(w_j,R_q)\big),
\label{eq:ecost}
\end{equation}
where $\pi=\mathrm{softmax}(u)$ over $\mathcal{J}_N$ and $R_q$ denotes the ground-truth response track of training query $q$. Unlike a cross-entropy loss on a single correct candidate, this objective credits each candidate in proportion to its temporal overlap with the ground truth, consistent with the temporal evaluation metrics. The $M$ highest-scoring candidates form the set $\mathcal{J}_M$, which is passed to localisation.

\paragraph{Candidate choice.}
\label{sec:localise}
As every observation is tracked once it has ended, each candidate in $\mathcal{J}_M$ is associated with a complete track $\mathcal{Y}_j$ and a set of crops $\mathcal{C}_j$. Instead of directly accepting the highest-ranked candidate, the final selection is therefore made by comparing these candidate responses. To this end, a learned verifier estimates whether the crops of each candidate depict the queried instance. For every crop $c\in\mathcal{C}_j$, a shared multilayer perceptron $f$ embeds the similarities between the query and the crop, and the resulting embeddings are aggregated over the crops of the candidate,
\begin{equation}
z_j=\omega^{\top}\Big[\operatorname*{mean}_{c\in\mathcal{C}_j}f(Q,c)\ ;\ \max_{c\in\mathcal{C}_j}f(Q,c)\Big].
\label{eq:verify}
\end{equation}
The final selection is performed by a chooser $\gamma$, implemented as a gradient-boosted tree classifier~\cite{friedman2001gbm}, which scores each candidate based on a feature vector $x_j$ comprising the verifier score $z_j$, the rank of the candidate and descriptors of its track and of the retrieval, each additionally expressed relative to the best candidate in $\mathcal{J}_M$,
\begin{equation}
j^\star=\arg\max_{j\in\mathcal{J}_M}\gamma(x_j),
\label{eq:choose}
\end{equation}
To avoid unnecessary deviations from the re-ranker, the highest-ranked candidate is replaced only if $\gamma$ prefers another candidate by more than a margin. In this way, the verifier resolves ambiguities between look-alike objects that a single appearance vector cannot distinguish, while the chooser weighs this evidence against the quality of each candidate's track.

\paragraph{Response refinement and confidence.}
The response is given by the stored track of the selected slot up to the query time, $\hat R=\{(t,b_t)\in\mathcal{Y}_{j^\star}:t<t_q\}$, whose temporal extent, rather than the candidate interval $w_{j^\star}$, defines the predicted occurrence. Since the boxes produced by the tracker are often loose, typically extending beyond the object, they are refined using the stored crops. A small refinement head $\Phi$ takes each crop of $\mathcal{C}_{j^\star}$ together with the query, both encoded by a frozen backbone, and predicts a correction $\Delta=(\delta_x,\delta_y,\delta_w,\delta_h)$ of the box in that frame, with centre $(x,y)$ and size $(w,h)$, following the parameterisation of~\cite{fasterrcnn},
\begin{equation}
(x,y,w,h)\ \mapsto\ \big(x+w\,\delta_x,\ y+h\,\delta_y,\ w\,e^{\delta_w},\ h\,e^{\delta_h}\big).
\label{eq:refine}
\end{equation}
Frames between stored crops receive the correction interpolated in time from their nearest refined frames, and no frame features need to be stored, as the crops are encoded only at query time. Finally, since the average-precision metrics rank the responses to all queries by their confidence, each response is assigned a confidence score. As the appearance similarity of the selected slot is a poor indicator of correctness, we learn this score from features $\psi$ available in memory, which describe the retrieval, the track and the agreement between the track and the boxes stored at the writes of the slot. Two classifiers, a multilayer perceptron $\eta_1$ and a gradient-boosted tree ensemble $\eta_2$, each predict whether the response reaches a spatio-temporal overlap of 0.25 with the ground truth, and the confidence averages their calibrated scores,

\begin{equation}
\kappa=\tfrac12\big(F_1(\eta_1(\psi))+F_2(\eta_2(\psi))\big),
\label{eq:conf}
\end{equation}
where $F_m$ denotes the empirical distribution function of the scores of model $m$ on its training predictions.

\begin{algorithm}[t]
\caption{Online memory construction.}
\label{alg:write}
\footnotesize
\begin{algorithmic}[1]
\Require video stream $(f_t)_{t=1}^{T}$; memory size $K$; buffer length $B$
\Ensure memory $M$ with at most $K$ slots
\State $M\gets\emptyset$;\ \ $\mathcal{B}\gets\emptyset$
\For{$t=1,\dots,T$}
  \State \textbf{Step 1 (Buffer).} Add $f_t$ to $\mathcal{B}$, drop frames older than $B$, and extend the open tracks to $f_t$.
  \If{$f_t$ is sampled for writing}
    \State \textbf{Step 2 (Encode).} $X_t\gets$ region tokens of $f_t$.
    \State \textbf{Step 3 (Write).}
    \For{each token $i$ of $X_t$}
      \If{$c_i\ge\theta$} update slot $j_i$ (Eq.~\ref{eq:update})
      \Else\ add a new slot, evicting the least recently updated one if $|M|=K$
      \EndIf
    \EndFor
    \State \textbf{Step 4 (Track).}
    \For{each slot $j$ whose observation has ended}
      \State $\mathcal{Y}_j,\mathcal{C}_j\gets$ track $j$ through $\mathcal{B}$ and select its crops
    \EndFor
  \EndIf
\EndFor
\State \Return $M$
\end{algorithmic}
\end{algorithm}
\begin{algorithm}[t]
\caption{Retrieval and localisation for a visual query.}
\label{alg:predict}
\footnotesize
\begin{algorithmic}[1]
\Require memory $M$; visual query $Q$; buffer $\mathcal{B}$
\Ensure response track $\hat R$; confidence $\kappa$
\State \textbf{Step 1 (Retrieve).} $\mathcal{J}_N\gets$ the $N$ slots most similar to $Q$ after temporal NMS.
\State \textbf{Step 2 (Re-rank).} $\mathcal{J}_M\gets$ the $M$ highest-scoring candidates of $\mathcal{J}_N$ under the re-ranker.
\State \textbf{Step 3 (Track).} Track every candidate in $\mathcal{J}_M$ whose observation is still in progress.
\State \textbf{Step 4 (Select).} $j^\star\gets$ the candidate chosen from the verifier scores.
\State \textbf{Step 5 (Refine).} $\hat R\gets$ the track of $j^\star$, refined with its stored crops.
\State \textbf{Step 6 (Score).} $\kappa\gets$ the confidence of the unrefined track of $j^\star$.
\State \Return $(\hat R,\kappa)$
\end{algorithmic}
\end{algorithm}

\section{Experiments and Results}
\label{sec:experiments}
\providecommand{\pending}{\textcolor{red}{--}}%
\providecommand{\cmk}{\checkmark}
\providecommand{\xmk}{$\times$}
\providecommand{\abmetrics}{tAP$_{25}$ & tAP & stAP$_{25}$ & stAP & Succ. & Rec.}
\providecommand{\dflt}{\textit{(default)}}
\providecolor{oursrow}{HTML}{FBE7DA}%
\providecolor{keyrow}{HTML}{E6EEF7}%

\subsection{Experimental Setup}
\label{sec:setup}

\paragraph{Datasets.}
We train and evaluate RETAIN on the Visual Queries 2D (VQ2D) task of the Ego4D Episodic Memory benchmark~\cite{grauman2022ego4d}, and compare it with existing VQL methods. VQ2D comprises egocentric clips recorded with head-mounted cameras in everyday environments, which are typically five minutes long, with the longest lasting 16 minutes, and are annotated at five frames per second. Each query specifies an object by a bounding box in a reference image, a query time $t_q$ and a ground-truth response track that delineates the most recent occurrence of the object before $t_q$, typically lasting about two seconds. The benchmark is divided into training (3,538 clips, 13,607 queries), validation (1,159 clips, 4,507 queries) and test (1,127 clips, 4,461 queries) splits. Although VQ2D was designed for the offline setting, its queries and metrics apply unchanged to the online setting.

\paragraph{Metrics.}
We report the official VQ2D metrics~\cite{grauman2022ego4d}. The temporal and spatio-temporal average precisions tAP$_{25}$ and stAP$_{25}$ count a response as correct if its temporal or spatio-temporal IoU (tIoU, stIoU) with the annotated response track is at least 0.25, with stAP$_{25}$ being the primary metric of the benchmark. Success is the fraction of queries whose response reaches an stIoU of at least 0.05, and recovery is the fraction of annotated frames whose box is recovered with an IoU of at least 0.5. Since our aim is a bounded memory, we additionally report storage and query time. Full formal definitions of all metrics are given in Sec.~\ref{sec:supp_metrics} of \suppname{}.

\paragraph{Implementation details.}
\label{sec:training}
All learned components are trained on the VQ2D training split, with 5\% of the clips held out for model selection. As the test annotations are not public and the official evaluation server no longer accepts submissions, we report results on the validation split, which remains unseen during development. Prior methods that report both splits perform similarly on validation and test~\cite{grauman2022ego4d,cocoformer,vqloc,relocate}, indicating that validation results transfer to the test split. Only the re-ranker, the verifier, the chooser, the refinement head and the confidence models are learned, while all other modules are frozen. Region tokens are computed from REN regions~\cite{ren} and DINOv3 ViT-L/16 features~\cite{dinov3}, and SAM\,3~\cite{sam3} serves as the tracker. Unless stated otherwise, frames are written at two frames per second into a memory of $K=2048$ slots with a buffer of $B=20$\,s. All methods are scored with the official evaluation code on the same 4,507 validation queries, and further details are provided in Sec.~\ref{sec:supp_impl} of \suppname{}.

\subsection{Results and Discussion}
\label{sec:main}

\begin{figure*}[t]
  \centering
  \includegraphics[width=\textwidth]{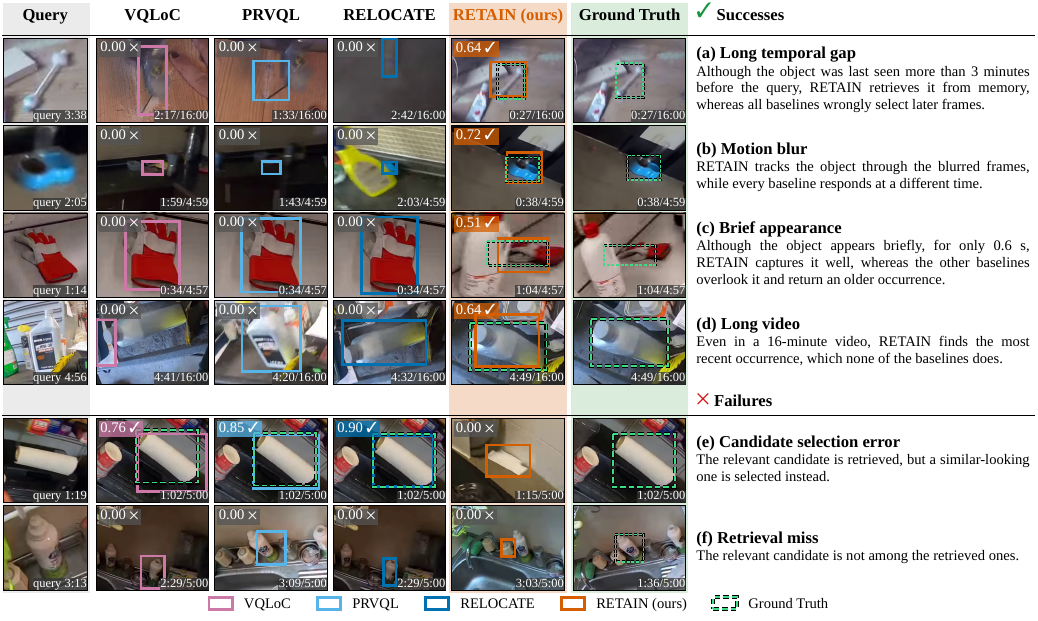}
  \caption{Qualitative comparison of RETAIN with existing VQL methods, covering successes (a--d) and failures (e, f) of RETAIN. Each response shows its stIoU, success (\checkmark) or failure ($\times$), and each frame its timestamp and the video length, while the query shows the time at which it is issued. All frames are shown as 4$\times$ close-ups for better visibility.}
  \label{fig:qual}
\end{figure*}

Table~\ref{tab:main} compares RETAIN with recent VQL methods on the VQ2D validation split, which are described in Sec.~\ref{sec:supp_baselines} of \suppname{}. We rerun VQLoC, PRVQL and RELOCATE with the authors' released code and weights, which also allows us to measure their storage and query time.\footnote{In Table~\ref{tab:main}, $^{*}$ denotes results taken from the original papers, since their code or weights are not publicly available for re-implementation, $^{\dagger}$ denotes training with additional data, and $^{\ddagger}$ denotes results on a 450-query subset of the validation split, for which recovery has not been reported.} Despite processing each video online and retaining only a fixed-size memory, RETAIN achieves the highest tAP$_{25}$, stAP$_{25}$ and success of all methods, with 0.61, 0.44 and 62.5\% respectively at $K=2048$ slots and 0.37\,GB of storage. This corresponds to relative gains of 30\% in tAP$_{25}$ and 5\% in stAP$_{25}$ over EAGLE, the strongest prior method, even though EAGLE is trained with additional data. RETAIN also outperforms RELOCATE, which uses an object-level encoding similar to ours with REN region tokens but stores the tokens of every frame instead of a bounded memory. Enlarging the memory to $K=4096$ slots further improves tAP$_{25}$ and success, and $K=8192$ yields the highest stAP$_{25}$. Only recovery remains slightly below that of EAGLE. Fig.~\ref{fig:qual} shows qualitative results under diverse conditions alongside those of other baselines, together with typical failure cases, and further examples are provided in Fig.~\ref{fig:supp_qual} of \suppname{}.
\begin{table}[t]\centering\small
\caption{Comparison of RETAIN with existing VQL methods on the Ego4D VQ2D validation split. Bold indicates the best result, while underline denotes the second-best.}
\label{tab:main}
\setlength{\tabcolsep}{3pt}
\begin{tabularx}{\linewidth}{Xrrrr}\toprule
Method & tAP$_{25}$ & stAP$_{25}$ & Succ. & Rec.\\\midrule
VQLoC~\cite{vqloc} & 0.28 & 0.21 & 51.9 & 42.8\\
PRVQL~\cite{prvql} & 0.33 & 0.25 & 55.6 & 43.3\\
HERO-VQL~\cite{herovql}$^{*}$ & 0.38 & 0.28 & 61.1 & 44.9\\
RELOCATE~\cite{relocate} & 0.47 & 0.35 & 57.8 & 47.3\\
EAGLE~\cite{eagle}$^{*}$$^{\dagger}$ & 0.47 & 0.42 & 61.3 & \textbf{52.1}\\
ESOM~\cite{esom}$^{*}$$^{\dagger}$$^{\ddagger}$ & 0.00 & 0.00 & 4.0 & --\\\midrule
\rowcolor{oursrow}Ours, $K{=}2048$ & \underline{0.61} & \underline{0.44} & \underline{62.5} & 49.8\\
\rowcolor{oursrow}Ours, $K{=}4096$ & \textbf{0.62} & \underline{0.44} & \textbf{63.1} & \underline{50.4}\\
\rowcolor{oursrow}Ours, $K{=}8192$ & \underline{0.61} & \textbf{0.45} & \textbf{63.1} & \underline{50.4}\\
\bottomrule\end{tabularx}
\end{table}

\paragraph{Efficiency.}
A central requirement of the online setting is that neither the storage nor the cost of answering a query grows with the length of the video. As the memory of RETAIN holds at most $K$ slots, its size is fixed by $K$ rather than by the length of the video, and with $K=2048$ it occupies 0.37\,GB together with the rolling buffer. A query is answered from this memory alone, without revisiting the video. Table~\ref{tab:efficiency} compares storage and query time with the methods that we rerun.\footnote{In Table~\ref{tab:efficiency}, $^{*}$ denotes the memory bound together with the 20\,s rolling buffer, and $^{\dagger}$ denotes the mean including the 29\% of queries whose candidate is still being tracked at query time.} On average, RETAIN answers a query 10--44$\times$ faster than these methods, and most queries take only 0.19\,s. In contrast, the offline methods store either the video itself or the region tokens of every frame and process them anew for every query, so that their storage and query time grow with the length of the video, reaching 20--1{,}021$\times$ our storage for an hour-long video.

\begin{table}[t]\centering\footnotesize
\caption{Comparison of RETAIN with existing VQL methods in terms of storage and latency. Values in parentheses denote factors relative to RETAIN.}
\label{tab:efficiency}
\setlength{\tabcolsep}{2pt}
\begin{tabular*}{\linewidth}{@{\extracolsep{\fill}}lrrrrr@{}}\toprule
 & \multicolumn{2}{c}{Storage (GB)} & \multicolumn{2}{c}{Query (s)} & GPU\\\cmidrule(lr){2-3}\cmidrule(lr){4-5}
Method & 5\,min & 1\,h & median & mean & (GB)\\\midrule
VQLoC & 0.62 {\scriptsize (1.7$\times$)} & 7.5 {\scriptsize (20$\times$)} & 50.8 {\scriptsize (267$\times$)} & 55.5 {\scriptsize (12$\times$)} & 15.5\\
PRVQL & 0.62 {\scriptsize (1.7$\times$)} & 7.5 {\scriptsize (20$\times$)} & 41.3 {\scriptsize (217$\times$)} & 47.0 {\scriptsize (10$\times$)} & 18.6\\
RELOCATE & 31.8 {\scriptsize (85$\times$)} & 382 {\scriptsize (1{,}021$\times$)} & 97.5 {\scriptsize (513$\times$)} & 200 {\scriptsize (44$\times$)} & 11.8\\\midrule
Ours, $K{=}2048$ & \textbf{0.37}$^*$ & \textbf{0.37}$^*$ & \textbf{0.19} & \textbf{$\approx$4.5}$^\dagger$ & \textbf{3.7}\\
\bottomrule\end{tabular*}
\end{table}

\subsection{Ablations}
\label{sec:ablations}

We analyse the contribution of each component of RETAIN and its key design choices through several ablations. Unless stated otherwise, every variant uses the complete pipeline with $K=2048$ slots. Whenever a variant changes the memory or the retrieval, the learned read components are retrained, so that each variant is evaluated fairly. Additional ablations and detailed results are provided in \suppname{} (Sec.~\ref{sec:supp_ablations}).

\begin{table}[t]\centering\small
\setlength{\tabcolsep}{4pt}
\caption{Component-wise ablation of RETAIN, removing one component at a time from the full pipeline. Values in parentheses denote differences relative to the full pipeline.}
\label{tab:abl_components}
\resizebox{\linewidth}{!}{\begin{tabular}{lllll}\toprule
Pipeline & tAP$_{25}$ & stAP$_{25}$ & Succ. & Rec.\\\midrule
Full \dflt & 0.613 & 0.441 & 62.5 & 49.8\\\midrule
\rowcolor{keyrow}w/o tracking & 0.507 {\scriptsize\textbf{($-$0.106)}} & 0.020 {\scriptsize\textbf{($-$0.421)}} & 40.6 {\scriptsize\textbf{($-$21.9)}} & 7.2 {\scriptsize\textbf{($-$42.6)}}\\
w/o choice & 0.601 {\scriptsize\textbf{($-$0.012)}} & 0.425 {\scriptsize\textbf{($-$0.016)}} & 59.6 {\scriptsize\textbf{($-$2.9)}} & 47.4 {\scriptsize\textbf{($-$2.4)}}\\
w/o verifier & 0.612 {\scriptsize\textbf{($-$0.001)}} & 0.436 {\scriptsize\textbf{($-$0.005)}} & 61.5 {\scriptsize\textbf{($-$1.0)}} & 49.1 {\scriptsize\textbf{($-$0.7)}}\\
w/o refinement & 0.613 {\scriptsize(0.000)} & 0.428 {\scriptsize\textbf{($-$0.013)}} & 61.9 {\scriptsize\textbf{($-$0.6)}} & 50.9 {\scriptsize(+1.1)}\\
w/o re-ranker & 0.601 {\scriptsize\textbf{($-$0.012)}} & 0.429 {\scriptsize\textbf{($-$0.012)}} & 61.0 {\scriptsize\textbf{($-$1.5)}} & 49.0 {\scriptsize\textbf{($-$0.8)}}\\
\rowcolor{keyrow}w/o confidence & 0.515 {\scriptsize\textbf{($-$0.098)}} & 0.321 {\scriptsize\textbf{($-$0.120)}} & 62.5 {\scriptsize(0.0)} & 49.8 {\scriptsize(0.0)}\\
\bottomrule\end{tabular}}
\end{table}

\begin{figure}[t]
  \centering
  \includegraphics[width=\linewidth]{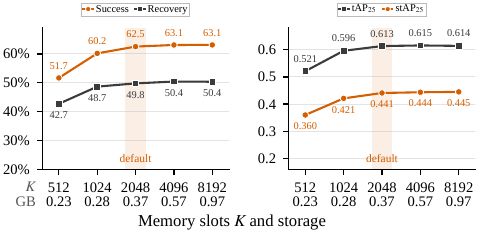}
  \caption{Effect of the number of memory slots ($K$) on storage and different performance metrics.}
  \label{fig:ksweep}
\end{figure}

\paragraph{Component-wise analysis.}
We remove one component at a time from the full pipeline to analyse its effect, with the results presented in Table~\ref{tab:abl_components}. Tracking is by far the most important component, since the memory localises an object only in the written frames, whereas a response track requires a box in every frame of the occurrence. Without it, stAP$_{25}$ falls to 0.020 and recovery to 7.2\%. The learned confidence is the second most important, as average precision depends on how the predictions are ranked across queries. Replacing it with cosine similarity lowers tAP$_{25}$ by 0.098 and stAP$_{25}$ by 0.120, even though the predicted tracks are unchanged. The remaining components contribute smaller but consistent gains. The candidate choice and the verifier mainly improve success by helping to distinguish visually similar objects, the re-ranker improves both AP and success, and box refinement raises stAP$_{25}$ at a small cost in recovery.

\ifpreprint\paragraph{Object-level versus frame-level memory.}
RETAIN stores the stream at the level of objects rather than frames. To isolate this choice, we replace the slots with a frame-level memory of the same storage, which keeps whole frames and is read with the same learned components. We consider two ways of selecting the stored frames: keeping the most recent ones, which densely covers a short window before the query, and keeping evenly spaced ones, which sparsely covers the whole stream. As shown in Table~\ref{tab:supp_framemem}, the object-level memory outperforms both by a large margin, reaching an stAP$_{25}$ of 0.441 against 0.290 and 0.131 and a success of 62.5\% against 41.6\% and 26.8\%. A store of recent frames can only answer queries about objects seen within the last few seconds, whereas a store of evenly spaced frames misses most occurrences that fall between the sampled frames. Storing objects instead of frames thus allows a fixed budget to cover minutes of video at the granularity of individual objects.

\paragraph{Write policy.}
The write policy (Sec.~\ref{sec:write}) rests on two design choices, merging and eviction. To isolate the impact of each, we remove them one at a time (Table~\ref{tab:abl_write}). As observed, merging is the most important choice, without which stAP$_{25}$ drops from 0.441 to 0.301 and success from 62.5\% to 43.2\%. This is because, without merging, every sighting of an object claims a new slot, so the objects currently in view quickly fill the memory and evict everything seen earlier. Our experiments further indicate that, without merging, a slot survives a median of only 6\,s instead of 64\,s, and the queried object remains in memory for only 56.6\% of queries instead of 88.8\%. In contrast, the eviction order matters little: objects that are seen repeatedly keep refreshing their slots, so the least recently updated slots are largely the oldest ones, and first-in, first-out eviction lowers stAP$_{25}$ by only 0.012. Finally, we replace the threshold policy with a policy learned with group-relative policy optimisation~\cite{grpo}, which decides for each token whether to discard it, merge it into a slot or add it as a new slot, and which slot to evict (details in Sec.~\ref{sec:supp_write_policy}). The learned policy stays within 0.5 points of the threshold policy on every metric. Since the threshold policy already keeps the queried object in memory for 88.8\% of queries, little room remains for better write decisions, and we therefore retain the simpler policy.

\begin{table}[t]\centering\small
\setlength{\tabcolsep}{4pt}
\caption{Comparison of the object-level memory of RETAIN with frame-level memories at the same storage.}
\label{tab:supp_framemem}
\begin{tabular}{@{}lrrrr@{}}\toprule
Memory & tAP$_{25}$ & stAP$_{25}$ & Succ. & Rec.\\\midrule
Object slots \dflt & \textbf{0.613} & \textbf{0.441} & \textbf{62.5} & \textbf{49.8}\\
Frames, most recent & 0.409 & 0.290 & 41.6 & 33.9\\
Frames, evenly spaced & 0.193 & 0.131 & 26.8 & 31.1\\
\bottomrule\end{tabular}
\end{table}

\begin{table}[t]\centering\small
\setlength{\tabcolsep}{4pt}
\caption{Ablation of the write policy, removing or replacing one design choice at a time. Values in parentheses denote differences relative to the full write policy, and coverage denotes the share of queries whose object occupies a slot at query time.}
\label{tab:abl_write}
\resizebox{\linewidth}{!}{\begin{tabular}{llllll}\toprule
Write policy & tAP$_{25}$ & stAP$_{25}$ & Succ. & Rec. & Coverage\\\midrule
Full \dflt & 0.613 & 0.441 & 62.5 & 49.8 & 88.8\\\midrule
\rowcolor{keyrow}w/o merging & 0.433 {\scriptsize\textbf{($-$0.180)}} & 0.301 {\scriptsize\textbf{($-$0.140)}} & 43.2 {\scriptsize\textbf{($-$19.3)}} & 32.8 {\scriptsize\textbf{($-$17.0)}} & 56.6\\
w/o recency eviction (FIFO) & 0.607 {\scriptsize\textbf{($-$0.006)}} & 0.429 {\scriptsize\textbf{($-$0.012)}} & 61.9 {\scriptsize\textbf{($-$0.6)}} & 49.1 {\scriptsize\textbf{($-$0.7)}} & 88.6\\
Learned policy (GRPO) & 0.610 {\scriptsize\textbf{($-$0.003)}} & 0.439 {\scriptsize\textbf{($-$0.002)}} & 62.0 {\scriptsize\textbf{($-$0.5)}} & 50.2 {\scriptsize(+0.4)} & 87.3\\
\bottomrule\end{tabular}}
\end{table}

\fi%

\paragraph{Memory size.}
The number of slots $K$ determines how many objects the memory can retain before older ones are evicted. As shown in Fig.~\ref{fig:ksweep}, success rises steeply from 51.7\% with 512 slots to 62.5\% with 2048 and saturates beyond that point, while storage keeps growing. With $K=2048$, the queried object is still present in memory for 88.8\% of queries, so most of the remaining errors arise after retrieval rather than from eviction (Sec.~\ref{sec:supp_memory}). We therefore adopt $K=2048$ as the best trade-off between accuracy and storage.

\ifpreprint\paragraph{Long video streams.}
VQ2D clips last only a few minutes, making it harder to test the performance of the memory over longer videos. We therefore join the clips of each Ego4D video into a single stream of up to 51 minutes and write one memory over it without resetting between clips, reusing all learned components unchanged. A single memory per video leaves stAP$_{25}$ and success unchanged within the 95\% bootstrap interval (0.439 vs.\ 0.441 and 62.3\% vs.\ 62.5\%), while tAP$_{25}$ decreases slightly from 0.613 to 0.596. The loss is concentrated in queries preceded by 15 to 30 minutes of video, which are all answered from a full memory (Table~\ref{tab:supp_longstream} in Sec.~\ref{sec:supp_longstream}). A fixed memory of 2,048 slots thus maintains its overall accuracy over streams many times longer than the benchmark clips.
\fi%

\paragraph{Region token encoder.}
Since both writing and retrieval rely on appearance similarity, the region tokens must distinguish individual object instances rather than only semantic categories. Table~\ref{tab:abl_encoder} compares encoders on identical REN regions, varying the backbone and how its patch features are pooled within each region, either by the learned region encoder of REN~\cite{ren} or by averaging. Self-supervised backbones clearly outperform language-aligned ones. Our default, which averages DINOv3~\cite{dinov3} features over each REN region, performs best, whereas SigLIP2~\cite{siglip2} and OpenCLIP~\cite{openclip} reach only 45.4\% and 43.2\% success. This is in line with prior findings that the features of language-aligned models capture fine-grained visual detail and correspondence across views considerably worse than those of self-supervised models~\cite{tong2024eyes,elbanani2024probing}. The pooling matters mainly for the weaker backbone. With DINOv2~\cite{dinov2}, the learned REN encoder clearly outperforms averaging, whereas DINOv3 features are discriminative enough for simple averaging over REN regions to perform best.

\paragraph{Re-ranker objective.}
Table~\ref{tab:abl_ranker} examines how the training objective of the re-ranker affects its ability to identify the most recent occurrence among visually similar candidates. All learned objectives improve upon ranking by cosine similarity, and minimising the expected cost of Eq.~\eqref{eq:ecost} yields higher accuracy than a listwise cross-entropy~\cite{listnet}, which regards a single candidate as correct and all remaining candidates as equally incorrect. Substituting the temporal distance to the annotated occurrence for $1-\mathrm{tIoU}$ as the cost leads to nearly identical results. This suggests that the improvement arises from assigning graded credit to the candidates according to their proximity to the correct occurrence rather than from the definition of the cost, consistent with the established benefit of graded over binary relevance in learning to rank~\cite{jarvelin2002cumulated}.

\begin{table}[t]\centering\small
\setlength{\tabcolsep}{4pt}
\caption{Evaluation results for different backbones and pooling strategies used to compute the region tokens. Values in parentheses denote differences relative to the default settings.}
\label{tab:abl_encoder}
\resizebox{\linewidth}{!}{\begin{tabular}{lllll}\toprule
Backbone, pooling & tAP$_{25}$ & stAP$_{25}$ & Succ. & Rec.\\\midrule
DINOv3, mean \dflt & 0.613 & 0.441 & 62.5 & 49.8\\\midrule
DINOv2, REN encoder~\cite{ren} & 0.590 {\scriptsize\textbf{($-$0.023)}} & 0.420 {\scriptsize\textbf{($-$0.021)}} & 60.8 {\scriptsize\textbf{($-$1.7)}} & 49.2 {\scriptsize\textbf{($-$0.6)}}\\
DINOv2, mean & 0.524 {\scriptsize\textbf{($-$0.089)}} & 0.345 {\scriptsize\textbf{($-$0.096)}} & 53.6 {\scriptsize\textbf{($-$8.9)}} & 43.8 {\scriptsize\textbf{($-$6.0)}}\\
SigLIP2, attention & 0.452 {\scriptsize\textbf{($-$0.161)}} & 0.275 {\scriptsize\textbf{($-$0.166)}} & 45.4 {\scriptsize\textbf{($-$17.1)}} & 36.7 {\scriptsize\textbf{($-$13.1)}}\\
OpenCLIP, mean & 0.433 {\scriptsize\textbf{($-$0.180)}} & 0.244 {\scriptsize\textbf{($-$0.197)}} & 43.2 {\scriptsize\textbf{($-$19.3)}} & 35.1 {\scriptsize\textbf{($-$14.7)}}\\
\bottomrule\end{tabular}}
\end{table}

\begin{table}[t]\centering\small
\setlength{\tabcolsep}{4pt}
\caption{Ablation analysing the effect of the training objective of the re-ranker. Values in parentheses denote differences relative to the default settings.}
\label{tab:abl_ranker}
\resizebox{\linewidth}{!}{\begin{tabular}{lllll}\toprule
Objective & tAP$_{25}$ & stAP$_{25}$ & Succ. & Rec.\\\midrule
Expected cost, $1-\mathrm{tIoU}$ \dflt & 0.613 & 0.441 & 62.5 & 49.8\\\midrule
Expected cost, time gap & 0.613 {\scriptsize(0.000)} & 0.441 {\scriptsize(0.000)} & 62.6 {\scriptsize(+0.1)} & 49.7 {\scriptsize\textbf{($-$0.1)}}\\
Listwise cross-entropy & 0.609 {\scriptsize\textbf{($-$0.004)}} & 0.436 {\scriptsize\textbf{($-$0.005)}} & 61.7 {\scriptsize\textbf{($-$0.8)}} & 49.0 {\scriptsize\textbf{($-$0.8)}}\\
Cosine similarity & 0.601 {\scriptsize\textbf{($-$0.012)}} & 0.429 {\scriptsize\textbf{($-$0.012)}} & 61.0 {\scriptsize\textbf{($-$1.5)}} & 49.0 {\scriptsize\textbf{($-$0.8)}}\\
\bottomrule\end{tabular}}
\end{table}

\section{Limitations and Future Work}
\label{sec:limitations}
RETAIN is currently trained and evaluated for 2D VQL. However, the same principle could naturally be extended to the 3D setting~\cite{grauman2022ego4d} by lifting the stored track of each slot to 3D using depth and camera pose. Similarly, the current evaluation is limited to the Ego4D VQ2D benchmark, which, to the best of our knowledge, is the only benchmark available for this task. \ifpreprint As its clips last at most 16 minutes, we test longer recordings by joining the clips of each video into streams of up to 51 minutes (Sec.~\ref{sec:ablations}), but datasets with longer continuous recordings would allow a more thorough evaluation of RETAIN as they emerge.\fi{} Furthermore, the same setup could also be extended to tasks such as streaming video question answering~\cite{moviechat,flashvstream} and Ego4D natural language queries~\cite{grauman2022ego4d} by integrating it with language models, broadening its applicability beyond VQL. Lastly, as its storage and query time remain constant irrespective of the video length, RETAIN is well suited to deployment on edge devices such as smart glasses, which we consider an exciting avenue for future work.

\section{Conclusion}
\label{sec:conclusion}
We propose RETAIN, the first memory-bounded online VQL framework, which processes the video as it streams, retains the key observations of each object in memory, and answers every query from this memory alone, without revisiting the video. Evaluations on the Ego4D VQ2D benchmark show that RETAIN outperforms offline methods on most metrics while maintaining constant storage and query time. We further perform extensive ablations and qualitative analyses, providing detailed insights into the role and working of each component of the architecture. These findings suggest that an object-level memory constructed online is a viable alternative to storing and searching the raw video, and this work will motivate further research on online memory for video understanding and its deployment on edge devices.

\section*{LLM Usage Statement}
We used Anthropic Claude Code to assist with code development, experiment scripting, and manuscript polishing, including the polishing of figures, charts and tables. All core research ideas, methodological designs, and scientific contributions were developed by the authors. We carefully reviewed and verified the outputs and take full responsibility for the methodology, experimental results, analysis, conclusions, and accuracy of the paper.

\section*{Code and Data Availability}
This work uses the videos and visual query annotations of the Ego4D VQ2D benchmark~\cite{grauman2022ego4d}, which are available from the Ego4D consortium under the Ego4D license agreement (\url{https://ego4d-data.org}). We thank the creators of Ego4D for making this data available, which made this research possible. The code of this work is publicly available at \url{https://github.com/SparshRastogi/RETAIN}, and an interactive demo is available at \url{https://sparshrastogi.github.io/RETAIN}.

\section*{Acknowledgements}
The authors gratefully acknowledge the research infrastructure and computational facilities, including but not limited to GPU and storage resources, provided by Thapar Institute of Engineering and Technology, Patiala, India, which enabled this work. We also thank Prof.\ Maninder Singh, Sahil Sharma and Vishal for their support in accessing and operating these resources.

{\small
    \bibliographystyle{ieeenat_fullname}
    \bibliography{main}

\begin{thebibliography}{43}
\providecommand{\natexlab}[1]{#1}
\providecommand{\url}[1]{\texttt{#1}}
\expandafter\ifx\csname urlstyle\endcsname\relax
  \providecommand{\doi}[1]{doi: #1}\else
  \providecommand{\doi}{doi: \begingroup \urlstyle{rm}\Url}\fi

\bibitem[Anwar et~al.(2025)Anwar, Welsh, Biswas, Pouya, and Chang]{remembr}
Abrar Anwar, John Welsh, Joydeep Biswas, Soha Pouya, and Yan Chang.
\newblock {ReMEmbR}: Building and reasoning over long-horizon spatio-temporal memory for robot navigation.
\newblock In \emph{IEEE International Conference on Robotics and Automation (ICRA)}, 2025.

\bibitem[Banani et~al.(2024)Banani, Raj, Maninis, Kar, Li, Rubinstein, Sun, Guibas, Johnson, and Jampani]{elbanani2024probing}
Mohamed~El Banani, Amit Raj, Kevis-Kokitsi Maninis, Abhishek Kar, Yuanzhen Li, Michael Rubinstein, Deqing Sun, Leonidas Guibas, Justin Johnson, and Varun Jampani.
\newblock Probing the {3D} awareness of visual foundation models.
\newblock In \emph{Proceedings of the IEEE/CVF Conference on Computer Vision and Pattern Recognition (CVPR)}, 2024.

\bibitem[B{\"a}rmann and Waibel(2022)]{barmann2022keys}
Leonard B{\"a}rmann and Alex Waibel.
\newblock Where did {I} leave my keys? -- episodic-memory-based question answering on egocentric videos.
\newblock In \emph{Proceedings of the IEEE/CVF Conference on Computer Vision and Pattern Recognition Workshops (CVPRW)}, 2022.

\bibitem[Cao et~al.(2026)Cao, Liu, Wang, Liu, Wang, Zhang, Yu, and Tu]{eagle}
Yifei Cao, Yu Liu, Guolong Wang, Zhu Liu, Kai Wang, Xianjie Zhang, Jizhe Yu, and Xun Tu.
\newblock {EAGLE}: Episodic appearance- and geometry-aware memory for unified {2D-3D} visual query localization in egocentric vision.
\newblock In \emph{Proceedings of the AAAI Conference on Artificial Intelligence}, 2026.

\bibitem[Cao et~al.(2007)Cao, Qin, Liu, Tsai, and Li]{listnet}
Zhe Cao, Tao Qin, Tie-Yan Liu, Ming-Feng Tsai, and Hang Li.
\newblock Learning to rank: From pairwise approach to listwise approach.
\newblock In \emph{Proceedings of the International Conference on Machine Learning (ICML)}, 2007.

\bibitem[Carion et~al.(2025)]{sam3}
Nicolas Carion et~al.
\newblock {SAM 3}: Segment anything with concepts.
\newblock \emph{arXiv preprint arXiv:2511.16719}, 2025.

\bibitem[Caron et~al.(2021)Caron, Touvron, Misra, J{\'e}gou, Mairal, Bojanowski, and Joulin]{dino}
Mathilde Caron, Hugo Touvron, Ishan Misra, Herv{\'e} J{\'e}gou, Julien Mairal, Piotr Bojanowski, and Armand Joulin.
\newblock Emerging properties in self-supervised vision transformers.
\newblock In \emph{Proceedings of the IEEE/CVF International Conference on Computer Vision (ICCV)}, 2021.

\bibitem[Chang et~al.(2025)]{herovql}
Joohyun Chang et~al.
\newblock {HERO-VQL}: Hierarchical, egocentric and robust visual query localization.
\newblock In \emph{British Machine Vision Conference (BMVC)}, 2025.

\bibitem[Chen et~al.(2018)Chen, Li, Sakaridis, Dai, and Gool]{dafasterrcnn}
Yuhua Chen, Wen Li, Christos Sakaridis, Dengxin Dai, and Luc~Van Gool.
\newblock Domain adaptive {Faster R-CNN} for object detection in the wild.
\newblock In \emph{Proceedings of the IEEE/CVF Conference on Computer Vision and Pattern Recognition (CVPR)}, 2018.

\bibitem[Cheng and Schwing(2022)]{xmem}
Ho~Kei Cheng and Alexander~G. Schwing.
\newblock {XMem}: Long-term video object segmentation with an {Atkinson-Shiffrin} memory model.
\newblock In \emph{European Conference on Computer Vision (ECCV)}, 2022.

\bibitem[Cheng et~al.(2024)Cheng, Oh, Price, Lee, and Schwing]{cutie}
Ho~Kei Cheng, Seoung~Wug Oh, Brian Price, Joon-Young Lee, and Alexander Schwing.
\newblock Putting the object back into video object segmentation.
\newblock In \emph{Proceedings of the IEEE/CVF Conference on Computer Vision and Pattern Recognition (CVPR)}, 2024.

\bibitem[Cherti et~al.(2023)Cherti, Beaumont, Wightman, Wortsman, Ilharco, Gordon, Schuhmann, Schmidt, and Jitsev]{openclip}
Mehdi Cherti, Romain Beaumont, Ross Wightman, Mitchell Wortsman, Gabriel Ilharco, Cade Gordon, Christoph Schuhmann, Ludwig Schmidt, and Jenia Jitsev.
\newblock Reproducible scaling laws for contrastive language-image learning.
\newblock In \emph{Proceedings of the IEEE/CVF Conference on Computer Vision and Pattern Recognition (CVPR)}, 2023.

\bibitem[Engel et~al.(2023)Engel, Somasundaram, Goesele, et~al.]{aria}
Jakob Engel, Kiran Somasundaram, Michael Goesele, et~al.
\newblock {Project Aria}: A new tool for egocentric multi-modal {AI} research.
\newblock \emph{arXiv preprint arXiv:2308.13561}, 2023.

\bibitem[Fan et~al.(2025)Fan, Feng, Tian, Liang, Lin, Huang, and Fan]{prvql}
Bing Fan, Yunhe Feng, Yapeng Tian, James~Chenhao Liang, Yuewei Lin, Yan Huang, and Heng Fan.
\newblock {PRVQL}: Progressive knowledge-guided refinement for robust egocentric visual query localization.
\newblock \emph{arXiv preprint arXiv:2502.07707}, 2025.

\bibitem[Friedman(2001)]{friedman2001gbm}
Jerome~H. Friedman.
\newblock Greedy function approximation: A gradient boosting machine.
\newblock \emph{The Annals of Statistics}, 29\penalty0 (5):\penalty0 1189--1232, 2001.

\bibitem[Grauman et~al.(2022)Grauman, Westbury, Byrne, Chavis, Furnari, Girdhar, Hamburger, Jiang, Liu, Liu, Martin, Nagarajan, et~al.]{grauman2022ego4d}
Kristen Grauman, Andrew Westbury, Eugene Byrne, Zachary Chavis, Antonino Furnari, Rohit Girdhar, Jackson Hamburger, Hao Jiang, Miao Liu, Xingyu Liu, Miguel Martin, Tushar Nagarajan, et~al.
\newblock {Ego4D}: Around the world in 3,000 hours of egocentric video.
\newblock In \emph{Proceedings of the IEEE/CVF Conference on Computer Vision and Pattern Recognition (CVPR)}, 2022.

\bibitem[Grauman et~al.(2024)Grauman, Westbury, Torresani, Kitani, Malik, et~al.]{egoexo4d}
Kristen Grauman, Andrew Westbury, Lorenzo Torresani, Kris Kitani, Jitendra Malik, et~al.
\newblock {Ego-Exo4D}: Understanding skilled human activity from first- and third-person perspectives.
\newblock In \emph{Proceedings of the IEEE/CVF Conference on Computer Vision and Pattern Recognition (CVPR)}, 2024.

\bibitem[J{\"a}rvelin and Kek{\"a}l{\"a}inen(2002)]{jarvelin2002cumulated}
Kalervo J{\"a}rvelin and Jaana Kek{\"a}l{\"a}inen.
\newblock Cumulated gain-based evaluation of {IR} techniques.
\newblock \emph{ACM Transactions on Information Systems}, 20\penalty0 (4):\penalty0 422--446, 2002.

\bibitem[Jiang et~al.(2023)Jiang, Ramakrishnan, and Grauman]{vqloc}
Hanwen Jiang, Santhosh~Kumar Ramakrishnan, and Kristen Grauman.
\newblock Single-stage visual query localization in egocentric videos.
\newblock In \emph{Advances in Neural Information Processing Systems (NeurIPS)}, 2023.

\bibitem[Joseph et~al.(2021)Joseph, Khan, Khan, and Balasubramanian]{owod}
K~J Joseph, Salman Khan, Fahad~Shahbaz Khan, and Vineeth~N Balasubramanian.
\newblock Towards open world object detection.
\newblock In \emph{Proceedings of the IEEE/CVF Conference on Computer Vision and Pattern Recognition (CVPR)}, 2021.

\bibitem[Khosla et~al.(2025{\natexlab{a}})Khosla, T, Schwing, and Hoiem]{relocate}
Savya Khosla, Sethuraman T, Alexander Schwing, and Derek Hoiem.
\newblock {RELOCATE}: A simple training-free baseline for visual query localization using region-based representations.
\newblock In \emph{Proceedings of the IEEE/CVF Conference on Computer Vision and Pattern Recognition (CVPR)}, 2025{\natexlab{a}}.

\bibitem[Khosla et~al.(2025{\natexlab{b}})Khosla, TV, Lee, Schwing, and Hoiem]{ren}
Savya Khosla, Sethuraman TV, Barnett Lee, Alexander Schwing, and Derek Hoiem.
\newblock {REN}: Fast and efficient region encodings from patch-based image encoders.
\newblock In \emph{Advances in Neural Information Processing Systems (NeurIPS)}, 2025{\natexlab{b}}.

\bibitem[Kirillov et~al.(2023)Kirillov, Mintun, Ravi, Mao, Rolland, Gustafson, Xiao, Whitehead, Berg, Lo, Doll{\'a}r, and Girshick]{sam}
Alexander Kirillov, Eric Mintun, Nikhila Ravi, Hanzi Mao, Chloe Rolland, Laura Gustafson, Tete Xiao, Spencer Whitehead, Alexander~C. Berg, Wan-Yen Lo, Piotr Doll{\'a}r, and Ross Girshick.
\newblock Segment anything.
\newblock In \emph{Proceedings of the IEEE/CVF International Conference on Computer Vision (ICCV)}, 2023.

\bibitem[Kordopatis-Zilos et~al.(2025)Kordopatis-Zilos, Stojni{\'c}, Manko, {\v{S}}uma, Ypsilantis, Efthymiadis, Laskar, Matas, Chum, and Tolias]{ilias}
Giorgos Kordopatis-Zilos, Vladan Stojni{\'c}, Anna Manko, Pavel {\v{S}}uma, Nikolaos-Antonios Ypsilantis, Nikos Efthymiadis, Zakaria Laskar, Ji{\v{r}}{\'i} Matas, Ond{\v{r}}ej Chum, and Giorgos Tolias.
\newblock {ILIAS}: Instance-level image retrieval at scale.
\newblock In \emph{Proceedings of the IEEE/CVF Conference on Computer Vision and Pattern Recognition (CVPR)}, 2025.

\bibitem[Lowe(2004)]{lowe2004sift}
David~G. Lowe.
\newblock Distinctive image features from scale-invariant keypoints.
\newblock \emph{International Journal of Computer Vision}, 2004.

\bibitem[Manigrasso et~al.(2026)Manigrasso, Dunnhofer, Furnari, Nottebaum, Finocchiaro, Marana, Forte, Farinella, and Micheloni]{esom}
Zaira Manigrasso, Matteo Dunnhofer, Antonino Furnari, Moritz Nottebaum, Antonio Finocchiaro, Davide Marana, Rosario Forte, Giovanni~Maria Farinella, and Christian Micheloni.
\newblock Online episodic memory visual query localization with egocentric streaming object memory.
\newblock In \emph{Proceedings of the IEEE/CVF Winter Conference on Applications of Computer Vision (WACV)}, 2026.

\bibitem[Oquab et~al.(2023)]{dinov2}
Maxime Oquab et~al.
\newblock {DINOv2}: Learning robust visual features without supervision.
\newblock \emph{arXiv preprint arXiv:2304.07193}, 2023.

\bibitem[Plizzari et~al.(2024)Plizzari, Goletto, Furnari, Bansal, Ragusa, Farinella, Damen, and Tommasi]{plizzari2024outlook}
Chiara Plizzari, Gabriele Goletto, Antonino Furnari, Siddhant Bansal, Francesco Ragusa, Giovanni~Maria Farinella, Dima Damen, and Tatiana Tommasi.
\newblock An outlook into the future of egocentric vision.
\newblock \emph{International Journal of Computer Vision}, 132:\penalty0 4880--4936, 2024.

\bibitem[Ravi et~al.(2025)]{sam2}
Nikhila Ravi et~al.
\newblock {SAM 2}: Segment anything in images and videos.
\newblock In \emph{International Conference on Learning Representations (ICLR)}, 2025.

\bibitem[Razavian et~al.(2014)Razavian, Azizpour, Sullivan, and Carlsson]{razavian2014cnn}
Ali~Sharif Razavian, Hossein Azizpour, Josephine Sullivan, and Stefan Carlsson.
\newblock {CNN} features off-the-shelf: An astounding baseline for recognition.
\newblock In \emph{Proceedings of the IEEE Conference on Computer Vision and Pattern Recognition Workshops (CVPRW)}, 2014.

\bibitem[Ren et~al.(2015)Ren, He, Girshick, and Sun]{fasterrcnn}
Shaoqing Ren, Kaiming He, Ross Girshick, and Jian Sun.
\newblock Faster {R-CNN}: Towards real-time object detection with region proposal networks.
\newblock In \emph{Advances in Neural Information Processing Systems (NeurIPS)}, 2015.

\bibitem[Shao et~al.(2024)]{grpo}
Zhihong Shao et~al.
\newblock {DeepSeekMath}: Pushing the limits of mathematical reasoning in open language models.
\newblock \emph{arXiv preprint arXiv:2402.03300}, 2024.

\bibitem[Shlapentokh-Rothman et~al.(2024)Shlapentokh-Rothman, Blume, Xiao, Wu, V, Tao, Lee, Torres, Wang, and Hoiem]{regionrevisited}
Michal Shlapentokh-Rothman, Ansel Blume, Yao Xiao, Yuqun Wu, Sethuraman~T V, Heyi Tao, Jae~Yong Lee, Wilfredo Torres, Yu-Xiong Wang, and Derek Hoiem.
\newblock Region-based representations revisited.
\newblock In \emph{Proceedings of the IEEE/CVF Conference on Computer Vision and Pattern Recognition (CVPR)}, 2024.

\bibitem[Sim{\'e}oni et~al.(2025)]{dinov3}
Oriane Sim{\'e}oni et~al.
\newblock {DINOv3}.
\newblock \emph{arXiv preprint arXiv:2508.10104}, 2025.

\bibitem[Sivic and Zisserman(2003)]{sivic2003videogoogle}
Josef Sivic and Andrew Zisserman.
\newblock {Video Google}: A text retrieval approach to object matching in videos.
\newblock In \emph{Proceedings of the IEEE International Conference on Computer Vision (ICCV)}, 2003.

\bibitem[Song et~al.(2024)Song, Chai, et~al.]{moviechat}
Enxin Song, Wenhao Chai, et~al.
\newblock {MovieChat}: From dense token to sparse memory for long video understanding.
\newblock In \emph{Proceedings of the IEEE/CVF Conference on Computer Vision and Pattern Recognition (CVPR)}, 2024.

\bibitem[Tong et~al.(2024)Tong, Liu, Zhai, Ma, LeCun, and Xie]{tong2024eyes}
Shengbang Tong, Zhuang Liu, Yuexiang Zhai, Yi Ma, Yann LeCun, and Saining Xie.
\newblock Eyes wide shut? exploring the visual shortcomings of multimodal {LLMs}.
\newblock In \emph{Proceedings of the IEEE/CVF Conference on Computer Vision and Pattern Recognition (CVPR)}, 2024.

\bibitem[Tschannen et~al.(2025)]{siglip2}
Michael Tschannen et~al.
\newblock {SigLIP 2}: Multilingual vision-language encoders with improved semantic understanding, localization, and dense features.
\newblock \emph{arXiv preprint arXiv:2502.14786}, 2025.

\bibitem[Xu et~al.(2022{\natexlab{a}})Xu, Fu, Li, Ghanem, Perez-Rua, and Xiang]{nfm}
Mengmeng Xu, Cheng-Yang Fu, Yanghao Li, Bernard Ghanem, Juan-Manuel Perez-Rua, and Tao Xiang.
\newblock Negative frames matter in egocentric visual query {2D} localization.
\newblock \emph{arXiv preprint arXiv:2208.01949}, 2022{\natexlab{a}}.

\bibitem[Xu et~al.(2022{\natexlab{b}})Xu, Li, Fu, Ghanem, Xiang, and Perez-Rua]{cocoformer}
Mengmeng Xu, Yanghao Li, Cheng-Yang Fu, Bernard Ghanem, Tao Xiang, and Juan-Manuel Perez-Rua.
\newblock Where is my wallet? modeling object proposal sets for egocentric visual query localization.
\newblock \emph{arXiv preprint arXiv:2211.10528}, 2022{\natexlab{b}}.

\bibitem[Yan et~al.(2021)Yan, Peng, Fu, Wang, and Lu]{stark}
Bin Yan, Houwen Peng, Jianlong Fu, Dong Wang, and Huchuan Lu.
\newblock Learning spatio-temporal transformer for visual tracking.
\newblock In \emph{Proceedings of the IEEE/CVF International Conference on Computer Vision (ICCV)}, 2021.

\bibitem[Zaheer et~al.(2017)Zaheer, Kottur, Ravanbakhsh, P{\'o}czos, Salakhutdinov, and Smola]{deepsets}
Manzil Zaheer, Satwik Kottur, Siamak Ravanbakhsh, Barnab{\'a}s P{\'o}czos, Ruslan Salakhutdinov, and Alexander~J. Smola.
\newblock Deep sets.
\newblock In \emph{Advances in Neural Information Processing Systems (NeurIPS)}, 2017.

\bibitem[Zhang et~al.(2025)]{flashvstream}
Haoji Zhang et~al.
\newblock {Flash-VStream}: Efficient real-time understanding for long video streams.
\newblock In \emph{Proceedings of the IEEE/CVF International Conference on Computer Vision (ICCV)}, 2025.

\end{thebibliography}
}

\clearpage
\suppstart%

\section{Implementation Details}
\label{sec:supp_impl}

\paragraph{Training and selection.} All design choices, including the number of training epochs, the training objectives and the thresholds, are made on held-out training clips, grouped by video so that no video contributes to both training and selection. The memory itself has no learned parameters, and each learned component trains within minutes to a few hours on a single GPU.

\paragraph{Write.} Regions are obtained with the region encoder of REN~\cite{ren}, prompted with a $48\times48$ point grid, and each region token is the average of the DINOv3 features within the region, yielding about 160 tokens per frame. A token updates its best-matching slot if their similarity is at least $\theta=0.725$, with update rate $\mu=0.5$, and a gap of more than $g=1$\,s starts a new observation (Sec.~\ref{sec:write}). Tracking stops after 8 consecutive frames without the object in the forward direction and after 2 in the backward direction, since a longer backward limit tends to drift onto earlier, similar-looking content.

\paragraph{Read.} Queries are answered from the $N=10$ highest-scoring slots after temporal suppression, each proposing its most recent observation extended by $\delta=0.8$\,s, and the chooser selects among the $M=3$ highest re-ranked candidates (Sec.~\ref{sec:read}). Each slot keeps up to $C=8$ JPEG crops of $112\times112$ pixels, which the refinement head encodes with DINOv2~\cite{dinov2}.

\section{Evaluation Metrics}
\label{sec:supp_metrics}

We report the official VQ2D metrics~\cite{grauman2022ego4d}. For a ground-truth response track $R=\{(t,b_t)\}_{t=t_s}^{t_e}$ and a prediction $\hat R=\{(t,\hat b_t)\}_{t=\hat t_s}^{\hat t_e}$, the temporal IoU (tIoU) measures the overlap of their time intervals, whereas the spatio-temporal IoU (stIoU) also compares their boxes frame by frame, so that it is high only if the prediction finds the object both at the right time and in the right place,
\begin{equation}
\begin{aligned}
\mathrm{tIoU}(R,\hat R)&=\frac{\big|[t_s,t_e]\cap[\hat t_s,\hat t_e]\big|}{\big|[t_s,t_e]\cup[\hat t_s,\hat t_e]\big|},\\
\mathrm{stIoU}(R,\hat R)&=\frac{\sum_t|b_t\cap\hat b_t|}{\sum_t|b_t\cup\hat b_t|}.
\end{aligned}
\end{equation}
Let $\mathrm{AP}^{\mathrm{t}}_{\vartheta}$ and $\mathrm{AP}^{\mathrm{st}}_{\vartheta}$ denote the average precision over all queries, where predictions are ranked by their confidence and a prediction counts as correct if its tIoU or stIoU, respectively, is at least $\vartheta$. The temporal and spatio-temporal average precisions are then $\mathrm{tAP}_{25}=\mathrm{AP}^{\mathrm{t}}_{0.25}$ and $\mathrm{stAP}_{25}=\mathrm{AP}^{\mathrm{st}}_{0.25}$. Of these, stAP$_{25}$ is the primary metric of the benchmark, whereas tAP$_{25}$ measures whether the correct occurrence is retrieved in time. Success is the fraction of the $|\mathcal{Q}|$ queries whose prediction overlaps the ground truth in space and time, and recovery is the fraction of ground-truth frames, pooled over all queries, whose box is recovered, where a frame without a predicted box counts as not recovered,
\begin{equation}
\begin{aligned}
\mathrm{Succ}&=\frac{1}{|\mathcal{Q}|}\sum_{q\in\mathcal{Q}}\mathbf{1}\big[\mathrm{stIoU}(R_q,\hat R_q)\ge 0.05\big],\\
\mathrm{Rec}&=\frac{\sum_{q}\big|\{t\in R_q:\mathrm{IoU}(b_t,\hat b_t)\ge 0.5\}\big|}{\sum_{q}|R_q|}.
\end{aligned}
\end{equation}

\section{Baseline Methods}
\label{sec:supp_baselines}
We rerun VQLoC, PRVQL and RELOCATE using the authors' released code and weights. For HERO-VQL, EAGLE and ESOM, the code or weights are not publicly available, and we therefore report the results from the original papers. All methods except ESOM are offline, \ie, they store the entire video and process it again once the query is known.

\paragraph{VQLoC~\cite{vqloc}.} VQLoC is a single-stage model trained end-to-end for VQL. It encodes the query and every frame with a shared, frozen DINOv2 backbone and relates the query to each frame with a cross-attention transformer. A spatio-temporal transformer then propagates these correspondences across neighbouring frames, and a prediction head outputs, for every frame, a bounding box and the probability that the object is present. The response track is obtained from the most recent peak of these probabilities.

\paragraph{PRVQL~\cite{prvql}.} PRVQL builds on VQLoC with a multi-stage refinement. In each stage, it predicts likely target regions in the video and extracts appearance and spatial knowledge from them, \ie, features of the most confident regions and target-aware attention maps. This knowledge refines the query and video features for the next stage, and the final stage predicts boxes and presence probabilities, from which the response track is obtained as in VQLoC.

\paragraph{RELOCATE~\cite{relocate}.} RELOCATE is a training-free method. It segments every frame into regions, encodes each region as a token, and retrieves the region tokens most similar to the query. The retrieved candidates are re-encoded from crops centred on them to improve their precision, and the most recent candidate is tracked bidirectionally with SAM\,2 to obtain the response track. Views of the object from this track are then added as further queries, and the search is repeated on the subsequent video. We use its variant with the region encoder of REN~\cite{ren}.

\paragraph{HERO-VQL~\cite{herovql}.} HERO-VQL is a query-conditioned transformer whose decoder attention is guided by the class token of the query and by principal-component maps of its parts. It is trained with egocentric augmentations, namely query replacement and frame reordering, and a consistency loss.

\paragraph{EAGLE~\cite{eagle}.} EAGLE combines a segmentation branch, whose meta-learned appearance memory is initialised from SAM masks, with a correlation-filter tracking branch that maintains a geometry memory. Both memories are specific to the query and are updated during inference. EAGLE is trained with additional EgoTracks and VISOR data.

\paragraph{ESOM~\cite{esom}.} ESOM is an online method that discovers objects with a detector, tracks them with single-object trackers and writes their tracks and frames into a memory, from which queries are answered. It is trained with additional EgoTracks and EgoObjects data.

\section{Additional Ablations}
\label{sec:supp_ablations}

To assess the robustness of RETAIN and the contribution of each of its design choices, we conduct several ablations in addition to those in Sec.~\ref{sec:ablations}\mainpaper{}. \ifpreprint We analyse the write protocol, including the storage and query time of different memory sizes, the training of the learned write policy, and the write rate (Tables~\ref{tab:abl_slots}--\ref{tab:abl_rate_grid}). We further analyse the tracking of observations, including the tracker backbone, the tracking limits and the tracking extent (Tables~\ref{tab:abl_extent}--\ref{tab:abl_extent_sam3}), and the read mechanism, namely what each slot stores for box refinement (Table~\ref{tab:abl_refiner}).
\fi

Unless stated otherwise, all rows use the full pipeline with $K{=}2048$ slots, including box refinement, on the 4,507 validation queries, where unanswered queries count as misses. In each table, the default setting is marked, the best value in each column is shown in bold and the second best is underlined, and a dash marks a measure that was not obtained.

\subsection{Memory Size and Query Time}
Table~\ref{tab:abl_slots} extends the analysis of the memory size in Sec.~\ref{sec:ablations}\mainpaper{} with storage and query time. Storage grows linearly with $K$, from 0.23\,GB at $K{=}512$ to 0.97\,GB at $K{=}8192$, whereas the time of the memory read and re-ranking grows only from 2.9 to 8.4\,ms for a 16-fold increase in slots. The remaining stages of a query do not depend on $K$ and take about 186\,ms, so the query time grows only from 189 to 195\,ms. The further gain of $K{=}4096$ and $K{=}8192$ over $K{=}2048$ (0.6 points of success) is comparable to the variation across training runs and within the bootstrap interval (Sec.~\ref{sec:supp_analyses}).
\begin{table}[t]\centering\small
\setlength{\tabcolsep}{4pt}
\caption{Effect of the number of memory slots ($K$) on storage, query time and performance. Read and query times denote the mean time of the memory read and re-ranking and of a complete query, respectively, excluding the tracking of observations that are still open.}
\label{tab:abl_slots}
\resizebox{\linewidth}{!}{\begin{tabular}{@{}llllrrrr@{}}\toprule
Slots $K$ & Storage (GB) & Read (ms) & Query (ms) & tAP$_{25}$ & stAP$_{25}$ & Succ. & Rec.\\\midrule
512 & 0.23 & 2.9 & 189 & 0.521 & 0.360 & 51.7 & 42.7\\
1024 & 0.28 & 3.7 & 190 & 0.596 & 0.421 & 60.2 & 48.7\\
2048 \dflt & 0.37 & 5.2 & 192 & 0.613 & 0.441 & \underline{62.5} & \underline{49.8}\\
4096 & 0.57 & 6.6 & 193 & \textbf{0.615} & \underline{0.444} & \textbf{63.1} & \textbf{50.4}\\
8192 & 0.97 & 8.4 & 195 & \underline{0.614} & \textbf{0.445} & \textbf{63.1} & \textbf{50.4}\\
\bottomrule\end{tabular}}
\end{table}

\ifpreprint\subsection{Learned Write Policy}\fi
\label{sec:supp_write_policy}
\ifpreprint
Sec.~\ref{sec:ablations} shows that a learned write policy performs on par with the threshold policy (Table~\ref{tab:abl_write}). Here we describe how this policy is trained.

\fi

\paragraph{Alternative write policy implementations.}
We further replace the threshold policy with a learned policy trained using GRPO. Given the current state of the memory, a small policy network decides for each token whether to discard it, merge it into a slot or add it as a new slot, and which slot to evict when the memory is full. Rather than learning these decisions from scratch, the network predicts corrections to the decision scores of the threshold policy, which are initialised to zero so that training starts from the threshold policy. During training, we sample $G{=}8$ write rollouts for each clip and read the memory of each rollout at the time of every query $q$. Each rollout is rewarded by the temporal overlap between the observation window $\hat w_q$ of the top-ranked slot and the ground-truth occurrence $R_q$,
\begin{equation}
r_q=\mathrm{tIoU}(\hat w_q,R_q),
\end{equation}
with $r_q=0$ if no slot is retrieved, which favours writes that keep the queried object in a single slot whose most recent observation matches the occurrence. Advantages are computed relative to the other rollouts for the same query and credited to the write decisions that involve the retrieved slot. The learned policy matches the threshold policy within 0.5 points on every metric, with slightly higher recovery (50.2\% vs.\ 49.8\%) but lower success (62.0\% vs.\ 62.5\%). This is consistent with the high query coverage of the threshold policy (88.8\%), which leaves little room for better write decisions, and we therefore retain the simpler policy.

\subsection{Write Rate and Prompt Grid}
We further analyse the effect of the write rate and the density of the prompt grid of the region encoder. These parameters affect which objects are written to the memory: a higher write rate enables capturing objects that are only briefly visible, whereas a denser prompt grid places prompt points on small objects that a coarser grid would miss. As shown in Table~\ref{tab:abl_rate_grid}, each parameter substantially improves every metric on its own. With a $32\times32$ grid, doubling the write rate raises stAP$_{25}$ from 0.340 to 0.394 and success by 4.6 points, and at 1\,fps, the denser grid raises stAP$_{25}$ to 0.393 and success by 6.0 points. Combining both yields our setting, which further raises stAP$_{25}$ to 0.441 and success to 62.5\%. The combined gain is smaller than the sum of the individual gains, since both factors primarily recover objects that are small or only briefly visible. The only exception is recovery, which with the dense grid is 0.6 points higher at 1\,fps than at 2\,fps. However, these improvements come at a proportionally higher encoding cost, since region extraction dominates the computation of the write path (Sec.~\ref{sec:supp_throughput}), so that the write rate and the grid density trade accuracy against efficiency. Higher write rates or denser grids may improve accuracy further, but we did not explore them given their computational cost.
\begin{table}[t]\centering\small
\setlength{\tabcolsep}{4pt}
\caption{Effect of the write rate, \ie, the number of frames written to memory per second, and of the density of the point grid with which the region encoder is prompted.}
\label{tab:abl_rate_grid}
\resizebox{\linewidth}{!}{\begin{tabular}{@{}llrrrr@{}}\toprule
Rate & Grid & tAP$_{25}$ & stAP$_{25}$ & Succ. & Rec.\\\midrule
1 fps & $32\times32$ & 0.504 & 0.340 & 53.2 & 42.8\\
2 fps & $32\times32$ & 0.557 & \underline{0.394} & 57.8 & 49.5\\
1 fps & $48\times48$ & \underline{0.562} & 0.393 & \underline{59.2} & \textbf{50.4}\\
2 fps & $48\times48$ \dflt & \textbf{0.613} & \textbf{0.441} & \textbf{62.5} & \underline{49.8}\\
\bottomrule\end{tabular}}
\end{table}

\subsection{Tracking Policy}
\label{sec:supp_tracking}
The tracking policy propagates each observation through the buffered frames once it has ended, to obtain a dense response track. The performance of the tracking policy depends on three factors, which we analyse in turn: the extent of tracking, the tracker backbone, and the tracking limits together with the buffer length (Tables~\ref{tab:abl_extent}--\ref{tab:abl_extent_sam3}).
\begin{table}[t]\centering\small
\setlength{\tabcolsep}{4pt}
\caption{Effect of the tracking extent of a selected observation, comparing tracking restricted to the frames in which the observation was written with tracking until the object is lost.}
\label{tab:abl_extent}
\resizebox{\linewidth}{!}{\begin{tabular}{@{}lrrrr@{}}\toprule
Extent & tAP$_{25}$ & stAP$_{25}$ & Succ. & Rec.\\\midrule
Within the candidate interval & 0.517 & 0.355 & 57.9 & 31.4\\
Until the object is lost \dflt & \textbf{0.613} & \textbf{0.441} & \textbf{62.5} & \textbf{49.8}\\
\bottomrule\end{tabular}}
\end{table}

\paragraph{Tracking extent.}
An observation in the memory covers only the frames in which the object was written and matched to its slot, \ie, sampled frames in which its appearance was close enough to the slot. The actual occurrence, however, is usually longer. The object is often already visible before it is first matched and remains visible after it was last matched, for instance when it is partially occluded, blurred by motion or seen from a different viewpoint. Tracking only within the matched interval therefore truncates the response track. Instead, we let the tracker follow the object from its matched frames until it is lost, which extends the track to the full extent of the occurrence. As shown in Table~\ref{tab:abl_extent}, this substantially improves every metric, raising stAP$_{25}$ from 0.355 to 0.441 and success from 57.9\% to 62.5\%. The largest gain is in recovery, from 31.4\% to 49.8\%, as a much larger part of the response track is localised.

\paragraph{Tracker backbone.}
The tracker backbone localises the object in each frame of a tracked observation, whereas the memory determines which observation is retrieved for a query. The backbone should therefore mainly affect the quality of the boxes rather than the retrieved occurrence. To verify this, we replace the SAM\,3 tracker of our architecture with SAM\,2. As shown in Table~\ref{tab:abl_tracker}, the retrieval metrics remain largely unchanged (tAP$_{25}$ 0.610 vs.\ 0.613, success 62.3\% vs.\ 62.5\%), indicating that RETAIN is largely independent of the tracker backbone in finding the correct occurrence. Only the quality of the boxes declines slightly, with stAP$_{25}$ decreasing from 0.441 to 0.424 and recovery from 49.8\% to 47.1\%, as both metrics measure the spatial accuracy of the predicted boxes.
\begin{table}[t]\centering\small
\setlength{\tabcolsep}{4pt}
\caption{Effect of the tracking backbone used to localise the selected observation in every frame, comparing SAM\,2 with SAM\,3.}
\label{tab:abl_tracker}
\resizebox{\linewidth}{!}{\begin{tabular}{@{}lrrrr@{}}\toprule
Tracker & tAP$_{25}$ & stAP$_{25}$ & Succ. & Rec.\\\midrule
SAM\,2 & 0.610 & 0.424 & 62.3 & 47.1\\
SAM\,3 \dflt & \textbf{0.613} & \textbf{0.441} & \textbf{62.5} & \textbf{49.8}\\
\bottomrule\end{tabular}}
\end{table}

\paragraph{Tracking limits and buffer length.}
A higher tolerance for lost frames before tracking stops allows the tracker to bridge brief occlusions, but also risks extending the track beyond the actual occurrence. This risk is particularly pronounced in the backward direction, where the object has often not yet entered the view and the tracker may drift onto earlier, similar-looking content. Table~\ref{tab:abl_extent_sam3} confirms this asymmetry. With a 10\,s buffer, increasing the limit from 3 to 8 lost frames in both directions improves success by 1.2 points, but reduces stAP$_{25}$ from 0.438 to 0.416 and tAP$_{25}$ from 0.607 to 0.582, as the predicted interval begins too early. Restricting the backward limit to 2 frames while retaining 8 in the forward direction avoids this degradation and preserves the higher success (62.6\%) without compromising the AP metrics. Finally, extending the buffer from 10\,s to 20\,s increases recovery from 46.9\% to 49.8\%, since a larger part of the response track preceding the first write becomes reachable, while the remaining metrics are nearly unaffected.
\begin{table}[t]\centering\small
\setlength{\tabcolsep}{4pt}
\caption{Effect of the tracking limits, \ie, the number of lost frames tolerated in the forward and backward direction, and of the buffer length.}
\label{tab:abl_extent_sam3}
\resizebox{\linewidth}{!}{\begin{tabular}{@{}llrrrr@{}}\toprule
Buffer & Limits (fwd / bwd) & tAP$_{25}$ & stAP$_{25}$ & Succ. & Rec.\\\midrule
10\,s & 3 / 3 & 0.607 & 0.438 & 61.4 & 46.4\\
 & 8 / 8 & 0.582 & 0.416 & \textbf{62.6} & 47.7\\
 & 8 / 2 & \textbf{0.614} & \underline{0.439} & \textbf{62.6} & 46.9\\\midrule
20\,s & 3 / 3 & 0.606 & 0.438 & 61.3 & 48.9\\
 & 8 / 8 & 0.564 & 0.411 & 61.9 & \textbf{50.6}\\
 & 8 / 2 \dflt & \underline{0.613} & \textbf{0.441} & \underline{62.5} & \underline{49.8}\\
\bottomrule\end{tabular}}
\end{table}

\subsection{Box Refinement}
We further analyse which visual evidence each slot needs to retain for box refinement. Boxes produced by the tracker are frequently loose, and correcting them at query time requires visual evidence of the object, although its frames are no longer available at that point. Since the required correction varies smoothly along a track, storing a small number of crops per slot and interpolating the corrections between them is expected to suffice, rather than retaining evidence for every tracked frame. As shown in Table~\ref{tab:abl_refiner}, storing at most eight JPEG crops of 112\,px per slot, which amounts to at most 136\,MB for 2,048 slots, achieves nearly the same accuracy as storing crop features for every tracked frame, whose size grows with the length of the video (stAP$_{25}$ 0.441 vs.\ 0.442, success 62.5\% vs.\ 62.7\%). Compared with no refinement, both variants improve stAP$_{25}$ from 0.428 to 0.441 and 0.442, respectively, while leaving tAP$_{25}$ unchanged, but slightly reduce recovery from 50.9\% to 49.8\%. This indicates that refinement tightens loose boxes, but occasionally perturbs boxes that were already well aligned.
\begin{table}[t]\centering\small
\setlength{\tabcolsep}{4pt}
\caption{Effect of the content stored in each slot for box refinement, together with the resulting memory size for $K{=}2048$.}
\label{tab:abl_refiner}
\resizebox{\linewidth}{!}{\begin{tabular}{@{}lrrrrl@{}}\toprule
Stored per slot & tAP$_{25}$ & stAP$_{25}$ & Succ. & Rec. & Memory\\\midrule
Nothing (no refinement) & 0.613 & 0.428 & 61.9 & \textbf{50.9} & 0\\
Crop features of every tracked frame & 0.613 & \textbf{0.442} & \textbf{62.7} & \underline{49.8} & unbounded\\
Up to 8 JPEG crops, 112\,px \dflt & 0.613 & \underline{0.441} & \underline{62.5} & \underline{49.8} & $\le$136\,MB\\
\bottomrule\end{tabular}}
\end{table}

\section{Robustness Analysis}
\label{sec:supp_analyses}
\ifpreprint\begin{figure*}[t]
  \centering
  \includegraphics[width=\textwidth]{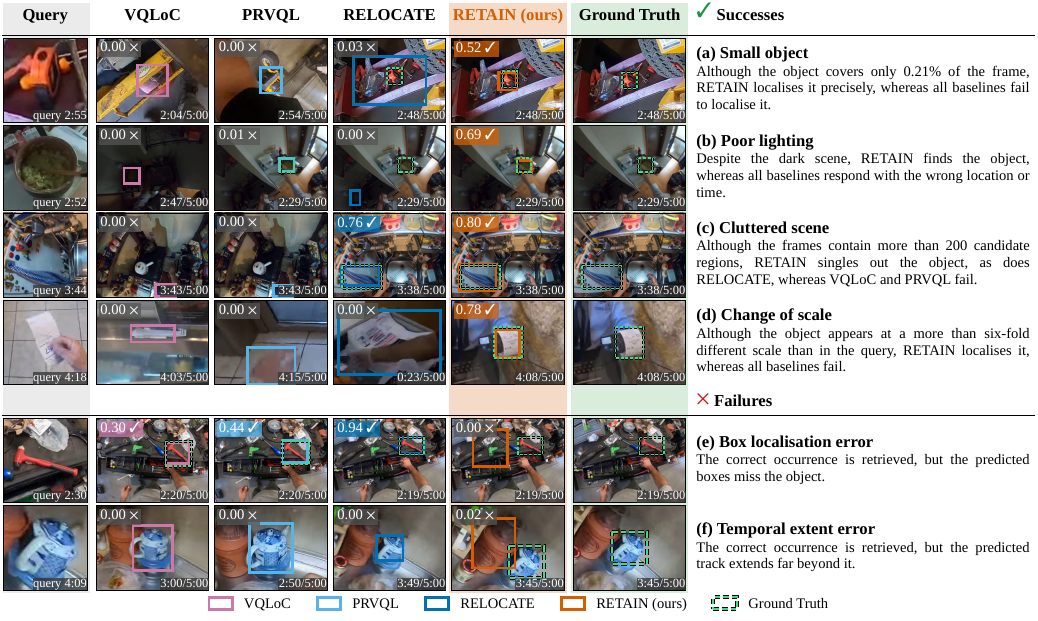}
  \caption{Further qualitative comparison of RETAIN with existing VQL methods, covering successes (a--d) and failures (e, f) of RETAIN. Each response shows its stIoU, success (\checkmark) or failure ($\times$), and each frame its timestamp and the video length, while the query shows the time at which it is issued. All frames are shown as 4$\times$ close-ups for better visibility.}
  \label{fig:supp_qual}
\end{figure*}
\fi%

We further analyse the robustness of RETAIN with respect to sampling noise, training randomness, the time elapsed before the query, the recency of the queried object, and object categories unseen during training.

\paragraph{Statistical significance.}
\label{sec:supp_abl_figs}
Since queries on the same video are not independent, we estimate confidence intervals with a video-level bootstrap, resampling the 414 validation videos with replacement 2,000 times and recomputing every metric on each resample. Table~\ref{tab:supp_significance} reports the 95\% intervals of the metrics of RETAIN and of its paired difference to each rerun baseline. All differences are significant, with the exception of the gain in recovery over RELOCATE ($+2.5$ points, interval $-0.2$ to $+5.0$). In particular, RETAIN improves over RELOCATE by 0.091 in stAP$_{25}$ (0.067 to 0.113) and by 4.7 points in success (2.7 to 6.8). Applying the same bootstrap to the ablations of Sec.~\ref{sec:supp_ablations}, removing any component or using fewer slots significantly reduces success, whereas the gains of larger memories ($K{=}4096$ and $8192$) and the difference between SAM\,3 and SAM\,2 are not significant, which supports our choice of $K{=}2048$ and the independence of retrieval from the tracker backbone.

\begin{table}[t]\centering\small
\setlength{\tabcolsep}{4pt}
\caption{Performance of RETAIN and its paired differences to each baseline. $\pm$ denotes half the width of the 95\% confidence interval of a video-level bootstrap.}
\label{tab:supp_significance}
\resizebox{\linewidth}{!}{\begin{tabular}{@{}lrrrr@{}}\toprule
 & tAP$_{25}$ & stAP$_{25}$ & Succ. & Rec.\\\midrule
Ours & 0.613 {\scriptsize$\pm$0.025} & 0.441 {\scriptsize$\pm$0.023} & 62.5 {\scriptsize$\pm$2.0} & 49.8 {\scriptsize$\pm$2.5}\\\midrule
Ours $-$ RELOCATE & +0.147 {\scriptsize$\pm$0.024} & +0.091 {\scriptsize$\pm$0.023} & +4.7 {\scriptsize$\pm$2.1} & +2.5 {\scriptsize$\pm$2.6}\\
Ours $-$ VQLoC & +0.335 {\scriptsize$\pm$0.023} & +0.236 {\scriptsize$\pm$0.022} & +10.6 {\scriptsize$\pm$1.9} & +7.0 {\scriptsize$\pm$2.6}\\
Ours $-$ PRVQL & +0.288 {\scriptsize$\pm$0.024} & +0.192 {\scriptsize$\pm$0.023} & +6.9 {\scriptsize$\pm$1.8} & +6.4 {\scriptsize$\pm$2.6}\\
\bottomrule\end{tabular}}
\end{table}

\paragraph{Variation across training runs.}
\label{sec:supp_seeds}
To assess the effect of training randomness, we retrain the learned read components that follow the re-ranker, \ie, the confidence model, the verifier and chooser, and the box refiner, with three further seeds, while keeping the memory and the tracks fixed. The re-ranker itself is kept fixed, since retraining it would change which candidates are tracked. As shown in Table~\ref{tab:supp_seeds}, stAP$_{25}$ and success vary only slightly across the four runs ($0.440\pm0.004$ and $62.5\pm0.2\%$), far below the margins over RELOCATE in Table~\ref{tab:supp_significance}. Recovery varies most ($48.9\pm1.5\%$), almost entirely due to the box refiner, and remains comparable to that of RELOCATE (47.3\%).

\begin{table}[t]\centering\small
\setlength{\tabcolsep}{4pt}
\caption{Variation of RETAIN across four training runs of the read components following the re-ranker.}
\label{tab:supp_seeds}
\resizebox{\linewidth}{!}{\begin{tabular}{@{}lrrrr@{}}\toprule
 & tAP$_{25}$ & stAP$_{25}$ & Succ. & Rec.\\\midrule
Default run & 0.613 & 0.441 & 62.5 & 49.8\\\midrule
Mean $\pm$ std & $0.615\pm0.003$ & $0.440\pm0.004$ & $62.5\pm0.2$ & $48.9\pm1.5$\\
Min--max & 0.611--0.619 & 0.435--0.443 & 62.3--62.8 & 47.2--50.5\\
\bottomrule\end{tabular}}
\end{table}

\paragraph{Longer video streams.}
\label{sec:supp_longstream}
VQ2D clips last only a few minutes, which is too short to test whether a memory of fixed size holds up over long videos. We therefore join the clips of each Ego4D video in temporal order into a single stream and write one memory over the whole stream, without resetting it between clips. Each query is answered from the memory as it is when the stream reaches the query. Since the memory now also holds objects from earlier clips, it fills up sooner, and the queried object may have been evicted before the query is issued. The benchmark provides each clip only up to its last query, so the stream contains only this footage, and the gaps between clips are treated as cuts. This yields 413 streams with up to 51 minutes of video before a query's clip, covering the same 4,507 queries, and all learned components are reused unchanged. Queries in the first clip of a video receive the same input as before and serve as a control.

As shown in Table~\ref{tab:supp_longstream}, a single memory per video leaves stAP$_{25}$ and success unchanged within the 95\% interval of a video-level bootstrap (0.439 against 0.441 and 62.3\% against 62.5\%), while tAP$_{25}$ decreases slightly, from 0.613 to 0.596. The loss grows with the amount of video streamed before the query's clip and is largest after 15 to 30 minutes, where every query is answered from a full memory and stAP$_{25}$ drops from 0.42 to 0.35. Queries after more than 30 minutes show no loss, but they come from only nine videos and are too few to draw a conclusion.

\begin{table}[t]\centering\small
\setlength{\tabcolsep}{4pt}
\caption{Comparison of RETAIN with one memory per clip (Clip) and one memory per video stream (Stream) on the same 4,507 queries, grouped by the amount of video streamed before the query's clip. Full denotes the share of queries answered from a full memory in the stream.}
\label{tab:supp_longstream}
\resizebox{\linewidth}{!}{\begin{tabular}{@{}lrrrrrrrr@{}}\toprule
 & & & \multicolumn{2}{c}{tAP$_{25}$} & \multicolumn{2}{c}{stAP$_{25}$} & \multicolumn{2}{c}{Succ.}\\\cmidrule(lr){4-5}\cmidrule(lr){6-7}\cmidrule(l){8-9}
Footage before the clip & Queries & Full & Clip & Stream & Clip & Stream & Clip & Stream\\\midrule
None (control) & 1{,}952 & 37\% & 0.599 & 0.599 & 0.433 & 0.433 & 61.5 & 61.5\\
0--5\,min & 1{,}026 & 76\% & 0.653 & 0.643 & 0.481 & 0.490 & 65.2 & 66.3\\
5--15\,min & 1{,}059 & 95\% & 0.616 & 0.574 & 0.437 & 0.438 & 62.2 & 61.9\\
15--30\,min & 366 & 100\% & 0.597 & 0.538 & 0.419 & 0.347 & 60.9 & 56.3\\
$>$30\,min & 104 & 100\% & 0.535 & 0.561 & 0.375 & 0.453 & 63.5 & 62.5\\\midrule
All & 4{,}507 & & 0.613 & 0.596 & 0.441 & 0.439 & 62.5 & 62.3\\
\bottomrule\end{tabular}}
\end{table}

\paragraph{Elapsed time, recency and memory occupancy.}
Table~\ref{tab:supp_bins} splits the validation queries by the time elapsed in the clip before the query, by the time since the queried object was last seen, by the number of occupied slots, and by clip length. Both methods lose accuracy as more time elapses before the query and on objects seen longer ago, but RETAIN degrades less: from the shortest to the longest fifth of elapsed times, its success falls by 11.0 points, compared with 12.9 points for RELOCATE. RETAIN outperforms RELOCATE in success and stAP$_{25}$ in every bin of these attributes, and its advantage is largest for objects seen long ago, with a success of 46.9\% on the least recent fifth of queries against 42.4\% for RELOCATE. Accuracy also decreases as the memory fills, from 66.5\% success with less than half of the slots occupied to 59.6\% with a full memory. RELOCATE, which stores the whole video, declines similarly on the same queries (from 61.3\% to 55.7\%), suggesting that this decline reflects the longer videos in which the memory fills rather than eviction itself.

\begin{table}[t]\centering\small
\setlength{\tabcolsep}{4pt}
\caption{Comparison of RETAIN with RELOCATE on the validation queries, grouped by query attribute. Occupied slots are recorded for the 4,504 queries that RETAIN answers.}
\label{tab:supp_bins}
\resizebox{\linewidth}{!}{\begin{tabular}{@{}lrrrrr@{}}\toprule
 & & \multicolumn{2}{c}{stAP$_{25}$} & \multicolumn{2}{c}{Succ.}\\\cmidrule(lr){3-4}\cmidrule(l){5-6}
Bin & Queries & RELOCATE & Ours & RELOCATE & Ours\\\midrule
\rowcolor{gray!12}\multicolumn{6}{@{}l}{\emph{Time elapsed before the query (s)}}\\
$\le 37$ & 902 & 0.42 & \textbf{0.48} & 63.3 & \textbf{66.9}\\
$37$--$82$ & 902 & 0.38 & \textbf{0.47} & 60.8 & \textbf{66.4}\\
$82$--$145$ & 900 & 0.36 & \textbf{0.44} & 57.2 & \textbf{61.6}\\
$145$--$227$ & 901 & 0.34 & \textbf{0.46} & 57.2 & \textbf{61.9}\\
$>227$ & 902 & 0.27 & \textbf{0.36} & 50.4 & \textbf{55.9}\\
\midrule\rowcolor{gray!12}\multicolumn{6}{@{}l}{\emph{Time since the object was last seen (s)}}\\
$\le 3.0$ & 1{,}025 & 0.48 & \textbf{0.51} & 68.8 & \textbf{70.0}\\
$3.0$--$4.2$ & 946 & 0.37 & \textbf{0.50} & 61.6 & \textbf{69.5}\\
$4.2$--$6.8$ & 762 & 0.36 & \textbf{0.47} & 59.2 & \textbf{65.6}\\
$6.8$--$17$ & 875 & 0.33 & \textbf{0.39} & 55.3 & \textbf{59.7}\\
$>17$ & 899 & 0.22 & \textbf{0.31} & 42.4 & \textbf{46.9}\\
\midrule\rowcolor{gray!12}\multicolumn{6}{@{}l}{\emph{Occupied slots ($K{=}2048$)}}\\
$<1{,}024$ & 1{,}541 & 0.39 & \textbf{0.47} & 61.3 & \textbf{66.5}\\
$1{,}024$--$2{,}047$ & 1{,}332 & 0.34 & \textbf{0.44} & 56.4 & \textbf{61.6}\\
$2{,}048$ (full) & 1{,}631 & 0.33 & \textbf{0.42} & 55.7 & \textbf{59.6}\\
\midrule\rowcolor{gray!12}\multicolumn{6}{@{}l}{\emph{Clip length (s)}}\\
$\le 300$ & 3{,}057 & 0.37 & \textbf{0.47} & 59.4 & \textbf{64.6}\\
$300$--$480$ & 1{,}273 & 0.31 & \textbf{0.39} & 54.3 & \textbf{58.4}\\
$>480$ & 177 & 0.31 & \textbf{0.39} & 54.2 & \textbf{56.5}\\
\midrule\rowcolor{gray!12}\multicolumn{6}{@{}l}{\emph{Object size (\% of frame)}}\\
$\le 0.39$ & 902 & \textbf{0.20} & 0.14 & \textbf{43.9} & 36.8\\
0.39--0.81 & 901 & 0.29 & \textbf{0.41} & 52.8 & \textbf{60.3}\\
0.81--1.5 & 901 & 0.38 & \textbf{0.49} & 60.0 & \textbf{68.3}\\
1.5--2.9 & 901 & 0.45 & \textbf{0.56} & 64.4 & \textbf{71.9}\\
$>2.9$ & 902 & 0.47 & \textbf{0.60} & 67.7 & \textbf{75.4}\\
\midrule\rowcolor{gray!12}\multicolumn{6}{@{}l}{\emph{Frame sharpness}}\\
Blurry & 1{,}502 & 0.35 & \textbf{0.46} & 59.3 & \textbf{62.7}\\
Medium & 1{,}501 & 0.38 & \textbf{0.47} & 59.4 & \textbf{64.5}\\
Sharp & 1{,}501 & 0.33 & \textbf{0.41} & 54.7 & \textbf{60.5}\\
\bottomrule\end{tabular}}
\end{table}

\paragraph{Unseen object categories.}
\label{sec:supp_unseen}
Finally, Table~\ref{tab:supp_unseen} restricts the validation queries to objects whose category does not occur in the training split, under increasingly strict criteria, from an exact match of the object name to a semantic similarity below 0.7. RETAIN maintains its success on these queries (59.5\% to 60.8\%, compared with 62.5\% overall) and outperforms all baselines at every level, indicating that it does not rely on object categories seen during training. The margin over RELOCATE remains similar to that on all queries (2.9 to 5.3 points).

\begin{table}[t]\centering\small
\caption{Success (\%) of RETAIN and existing VQL methods on the validation queries whose object category does not occur in the training split, under increasingly strict criteria for an unseen category.}
\label{tab:supp_unseen}
\setlength{\tabcolsep}{4pt}
\resizebox{\linewidth}{!}{\begin{tabular}{@{}lrrrrr@{}}\toprule
Category unseen by & Queries & VQLoC & PRVQL & RELOCATE & Ours\\\midrule
All queries & 4{,}507 & 51.9 & 55.6 & 57.8 & \textbf{62.5}\\\midrule
Exact name & 699 & 48.1 & 51.8 & 55.9 & \textbf{60.8}\\
Lemmatised name & 663 & 47.2 & 50.4 & 55.4 & \textbf{60.3}\\
Head noun & 121 & 41.3 & 47.1 & 56.2 & \textbf{60.3}\\
Semantic sim.\ $<0.7$ & 173 & 43.4 & 45.7 & 56.6 & \textbf{59.5}\\
Semantic sim.\ $<0.8$ & 382 & 47.4 & 49.5 & 57.3 & \textbf{61.3}\\
Semantic sim.\ $<0.9$ & 604 & 47.8 & 50.7 & 55.6 & \textbf{60.9}\\
\bottomrule\end{tabular}}
\end{table}

\section{Failure Analysis}
\label{sec:supp_hardcases}

We further analyse the accuracy of RETAIN across query attributes and its failure modes.

\paragraph{Accuracy by query attribute.}
Beyond the recency of the queried object (Sec.~\ref{sec:supp_analyses}), Table~\ref{tab:supp_bins} also compares RETAIN with RELOCATE by the size of the object and the sharpness of the frame. RETAIN outperforms RELOCATE at every level of sharpness and for all but the smallest objects. On very small objects, covering at most 0.39\% of the frame, RETAIN is less accurate than RELOCATE (36.8\% against 43.9\% success). Such objects are covered by only few prompt points and are thus less reliably written to the memory, whereas RELOCATE can re-examine every stored frame once the query is known. Fig.~\ref{fig:supp_qual} shows further qualitative successes and failures.

\paragraph{Failure classes.}
Table~\ref{tab:supp_fail_stages} partitions the validation queries by the outcome of RETAIN. A failed response either retrieves the wrong occurrence, \ie, it does not overlap the annotated occurrence in time, or it retrieves the correct occurrence but localises it inaccurately, with a wrong temporal extent or wrong boxes. For a wrong occurrence, we further distinguish whether the queried object is among the ten slots read from the memory. The most frequent failure is selecting the wrong candidate (15.7\% of queries), whereas the object is absent from the slots read for only 5.6\%. The failure profile shifts with the difficulty of the query. For objects seen long before the query, failures shift from localisation towards memory recall and candidate selection, whereas for the smallest objects, all types of failure become more frequent.

\begin{table}[t]\centering\small
\setlength{\tabcolsep}{4pt}
\caption{Distribution of the outcomes of RETAIN on the validation query set.}
\label{tab:supp_fail_stages}
\resizebox{\linewidth}{!}{\begin{tabular}{@{}lrr@{}}\toprule
Outcome & Queries & Share (\%)\\\midrule
Success & 2{,}818 & 62.5\\
\midrule\rowcolor{gray!12}\multicolumn{3}{@{}l}{\emph{Wrong occurrence (no temporal overlap)}}\\
\quad Object not among the slots read & 253 & 5.6\\
\quad Wrong candidate selected & 707 & 15.7\\
\midrule\rowcolor{gray!12}\multicolumn{3}{@{}l}{\emph{Correct occurrence, inaccurate localisation}}\\
\quad Wrong temporal extent & 253 & 5.6\\
\quad Wrong boxes & 473 & 10.5\\
\midrule
No response & 3 & 0.1\\
\bottomrule\end{tabular}}
\end{table}

\paragraph{Memory coverage.}
\label{sec:supp_memory}
Finally, we examine whether failures originate in the memory itself. On a sample of 100 validation clips, the queried object still occupies a slot at query time for 88.8\% of queries (Table~\ref{tab:abl_write}), so that eviction removes the queried object only for a small share of queries. Consistently, only 5.6\% of all queries fail because the object is not among the slots read (Table~\ref{tab:supp_fail_stages}), whereas most failures arise after retrieval, in the selection of the candidate or in its localisation.

\section{Runtime Analysis}
\label{sec:supp_throughput}
Table~\ref{tab:supp_throughput} reports the computational cost of the memory write on a single A100 GPU, measured on 20 validation clips of varying length. The write operates 3.3 times faster than real time, processing 6.6 frames per second at a write rate of 2 frames per second. Region extraction accounts for more than half of this cost, whereas the memory update itself requires only 5\,ms per frame.

\ifpreprint\edef\runtimebegin{\noexpand\begin{table}[\runtimefloat]}\runtimebegin\centering\small
\setlength{\tabcolsep}{4pt}
\caption{Computational cost of each stage of the memory write per frame on a single A100 GPU, at a write rate of 2 frames per second. The real-time factor denotes the seconds of video processed per second of computation.}
\label{tab:supp_throughput}
\resizebox{\linewidth}{!}{\begin{tabular}{@{}lrrr@{}}\toprule
Stage & Time (ms) & Share (\%) & Real-time factor\\\midrule
Frame decoding & 15.0 & 10 & 33\\
Region extraction (REN) & 84.7 & 56 & 5.9\\
Region encoding (DINOv3) & 24.5 & 16 & 20\\
Memory update & 4.9 & 3 & 103\\
Observation bookkeeping & 21.6 & 14 & 23\\\midrule
\textbf{Total} & \textbf{150.7} & \textbf{100} & \textbf{3.3}\\
\bottomrule\end{tabular}}
\end{table}
\fi

\paragraph{Tracking cost.}
Tracking each observation upon its completion (Sec.~\ref{sec:write}) constitutes the dominant cost of RETAIN. With SAM\,3, tracking all observations would require approximately 930\,s of computation per second of video. Our evaluation therefore tracks only the candidates retrieved for each query, which yields identical predictions, since only retrieved candidates can be selected, but does not render the write real time. Selecting observations for tracking at the time they end does not resolve this limitation, as the observations required by subsequent queries are not distinguishable from the remaining ones at that stage. We therefore investigate two complementary approaches to reducing the tracking cost.

\paragraph{Lighter trackers.}
Table~\ref{tab:supp_tracker_size} reports the effect of replacing SAM\,3 with SAM\,2.1 trackers of decreasing capacity. stAP$_{25}$ decreases with tracker capacity, from 0.441 to 0.415, whereas success varies by less than one point, indicating that retrieval is largely independent of the tracker. However, even the smallest tracker reduces the tracking cost by only about one third, as the cost is dominated by the propagation of each object through its frames rather than by the encoding of the frames.

\ifpreprint\edef\runtimebegin{\noexpand\begin{table}[\runtimefloat]}\runtimebegin\centering\small
\setlength{\tabcolsep}{4pt}
\caption{Effect of the tracker size, using SAM\,2.1 in its large (L), base+ (B+) and tiny (T) variants, where SAM\,2.1-L corresponds to the SAM\,2 tracker of Table~\ref{tab:abl_tracker}. Enc.\ denotes the cost of the tracker's image encoder per frame, and SAM\,3, 2\,fps denotes efficient tracking with shared frames and propagation at the write rate.}
\label{tab:supp_tracker_size}
\resizebox{\linewidth}{!}{\begin{tabular}{@{}lrrrrr@{}}\toprule
Tracker & Enc. (ms) & tAP$_{25}$ & stAP$_{25}$ & Succ. & Rec.\\\midrule
SAM\,3 \dflt & 46.7 & \textbf{0.613} & \textbf{0.441} & \textbf{62.5} & \textbf{49.8}\\
SAM\,2.1-L & 32.7 & 0.610 & 0.424 & 62.3 & 47.1\\
SAM\,2.1-B+ & 15.7 & 0.607 & 0.422 & 61.8 & 46.6\\
SAM\,2.1-T & 9.6 & 0.607 & 0.415 & 61.9 & 44.9\\
\midrule
SAM\,3, 2\,fps & 46.7 & 0.606 & 0.385 & 61.8 & 39.4\\
\bottomrule\end{tabular}}
\end{table}
\fi

\paragraph{Efficient tracking.}
Since each observation is tracked in a separate pass over the buffered frames, each frame is processed repeatedly. Encoding each frame once and sharing it across all tracked objects leaves every track unchanged and approximately halves the cost. Restricting propagation to the frames written to memory, at 2 frames per second, reduces the total cost approximately five-fold, to about 170\,s of computation per second of video with SAM\,3. As shown in Table~\ref{tab:supp_tracker_size}, this reduces stAP$_{25}$ from 0.441 to 0.385, while success remains largely unchanged (61.8\% against 62.5\%). Tracking every observation thus remains approximately two orders of magnitude slower than real time on a single GPU, and real-time tracking remains an important direction for future work.

\end{document}